\def\cvprfinalmode{1}
\documentclass[10pt,twocolumn,letterpaper]{article}

\ifdefined\cvprfinalmode
  \usepackage{cvpr}
\else
  \usepackage[review]{cvpr}
\fi

\usepackage{cuted}      % 2-column teaser (strip environment)
\usepackage{currfile}
\usepackage{caption}
\usepackage{multirow}
\usepackage{array}
\usepackage{makecell}
\usepackage{pifont}
\usepackage{tikz}
\usetikzlibrary{positioning,arrows.meta,calc,fit,backgrounds,shapes.geometric,decorations.pathreplacing}
\usepackage{microtype}

\newif\ifshowdraft
\showdrafttrue
\definecolor{provcolor}{RGB}{214,96,0}
\ifshowdraft
  \newcommand{\TODO}[1]{{\color{red}\textbf{[TODO: #1]}}}
  
\else
  \newcommand{\TODO}[1]{}
  
\fi

\newcommand{\method}{Photo2Pano\xspace}
\newcommand{\gp}{GeoPose3K\xspace}
\newcommand{\venturi}{Venturi\xspace}
\newcommand{\lar}{LandscapeAR\xspace}
\newcommand{\dataset}{Photo2Pano dataset\xspace}

\newcommand{\dg}{^\circ}
\newcommand{\vect}[1]{\mathbf{#1}}
\newcommand{\R}{\mathbb{R}}
\newcommand{\hfov}{F}
\DeclareMathOperator{\wrapop}{wrap}
\DeclareMathOperator{\softmax}{softmax}
\DeclareMathOperator{\LN}{LN}
\DeclareMathOperator{\MHA}{MHA}
\DeclareMathOperator{\atantwo}{atan2}
\newcommand{\paragraphdot}[1]{\paragraph{#1.}}

\setlist{nosep,leftmargin=*}

\definecolor{cvprblue}{rgb}{0.21,0.49,0.74}
\usepackage[pagebackref,breaklinks,colorlinks,allcolors=cvprblue]{hyperref}

\def\confName{CVPR}
\def\confYear{2027}

\title{Photo2Pano: Calibration-Free Cross-Modal Camera Orientation and Field-of-View Estimation by Matching Photographs to Synthetic Panoramas}

\author{Martin Kubi\v{c}ka \qquad Martin \v{C}ad\'ik \qquad Tom\'a\v{s} Pol\'a\v{s}ek\\
Brno University of Technology, Faculty of Information Technology, Czech Republic\\
{\tt\small \{ikubicka,cadik,ipolasek\}@fit.vut.cz}% TODO: verify e-mail addresses
}

\begin{document}
\maketitle
\begin{strip}
\centering
\vspace{-1.2em}
\includegraphics[width=\linewidth]{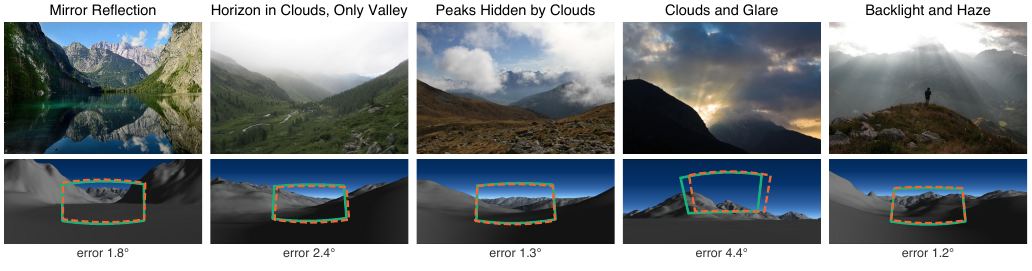}
\captionsetup{hypcap=false}
\captionof{figure}{\textbf{Which way was the camera facing?}
Given a photo with \emph{unknown} intrinsics (\textbf{top}) and an untextured DEM panorama rendered at the camera position (\textbf{bottom}, cropped), \method estimates camera yaw, pitch, and roll, plus optional horizontal FoV.
\textbf{Green}: ground-truth photo outline; dashed \textbf{orange}: \method estimate (drawn with the ground-truth FoV to isolate orientation), with geodesic orientation error shown below.
Challenging test examples from the \dataset, cropped and scaled per scene (failure cases in the supplement).}
\captionsetup{hypcap=true}
\label{fig:teaser}
\vspace{-0.4em}
\end{strip}

\begin{abstract}
Many outdoor photos carry a location tag, yet almost none record camera orientation.
Naming mountain peaks, anchoring outdoor augmented reality, verifying images, and navigating drones or autonomous vehicles all require the missing 3-DoF orientation.
Existing methods match skylines, edges, or semantic segments to a panorama rendered from a digital elevation model (DEM). However, they require a known field-of-view (FoV) and fail when clouds, snow, or foreground objects hide those cues.
We present \method, a cross-modal transformer that predicts the 3-DoF orientation of an uncalibrated photo from a rendered DEM panorama. Operating without a known FoV, it remains accurate even under partial occlusion, weather, and seasonal changes. 
Further, we introduce the \dataset, pairing over 20,000 mountain photos with rendered panoramas, ground-truth poses, and FoVs for training and evaluation.
Compared with baselines given a known FoV on an established benchmark, \method reduces the best mean error almost threefold and the best median by a quarter.
Moreover, an auxiliary head estimates the FoV comparably to single-image methods fine-tuned on the \dataset.
Code, models and the dataset \iftoggle{cvprfinal}{are available at \url{https://cphoto.fit.vutbr.cz/photo2pano}}{will be released}.
\end{abstract}

\section{Introduction}
\label{sec:intro}

Naming the peaks in a mountain photo~\cite{baboud2011automatic,porzi2017automatic,fedorov2016framework}, anchoring outdoor augmented reality (AR)~\cite{brejcha2020landscapear}, verifying imagery in the wild, or orienting drones~\cite{couturier2021review} and autonomous vehicles~\cite{fervers2023uncertainty} all require the camera's 3-DoF orientation---\emph{which way it was facing}, not merely \emph{where it stood}. Even when recorded, onboard smartphone compasses suffer from mean errors of $10\dg$--$30\dg$~\cite{blum2013smartphone}. Internet and archival photos routinely lack orientation metadata altogether, as well as the EXIF tags needed to recover the field-of-view (FoV).

The established approach renders a $360\dg$ panorama from a digital elevation model (DEM) at the camera position and registers the photo to it~\cite{brejcha2018camera}.
Baboud \etal~\cite{baboud2011automatic} match photo edges to rendered silhouettes via cross-correlation (VCC-2011) and robust silhouette matching (m3D), while Brejcha and \v{C}ad\'ik~\cite{brejcha2018camera} combine VCC-2011 with spherical cross-correlations of semantic segments over $SO(3)$ (CF-VCC-2011).
These pipelines define the state of the art (SOTA) on mountain benchmarks~\cite{brejcha2018camera}, yet share three limitations.
First, they require a known FoV to place the photo on the sphere at the correct scale~\cite{baboud2011automatic,brejcha2018camera}.
Second, they rely on intermediate cues: edges and skylines that clouds, snow, vegetation, or foreground objects corrupt~\cite{baboud2011automatic,brejcha2018camera}, or semantic segments that require accurate vector maps~\cite{brejcha2018camera}.
Finally, exhaustive search is slow: Brejcha and \v{C}ad\'ik~\cite{brejcha2018camera} report that m3D takes hours per query over the full rotation space.
Generic learned matchers~\cite{he2025matchanything,leroy2024grounding,wang2024dust3r} avoid such cues, but fail to select the view of the panorama that shows the photo (\cref{sec:exp_sota}).

\begin{figure*}[t]
\centering
\resizebox{\textwidth}{!}{%
\begin{tikzpicture}[
  font=\sffamily\footnotesize,
  >={Stealth[length=1.8mm]},
  blk/.style={draw=black!55, rounded corners=2pt, align=center, inner sep=3pt, line width=0.45pt},
  enc/.style={blk, fill=cvprblue!14},
  att/.style={blk, fill=orange!16},
  pool/.style={blk, fill=teal!14},
  head/.style={blk, fill=violet!10, text width=2.6cm, minimum height=0.5cm},
  op/.style={blk, fill=black!4},
  lbl/.style={align=center, font=\sffamily\footnotesize, text=black!80},
  ttl/.style={font=\sffamily\footnotesize\bfseries},
  arr/.style={->, line width=0.6pt, draw=black!70},
]
%% ---------------- inputs ----------------
\node[inner sep=0] (tiles) at (1.65,3.75) {\includegraphics[width=3.3cm]{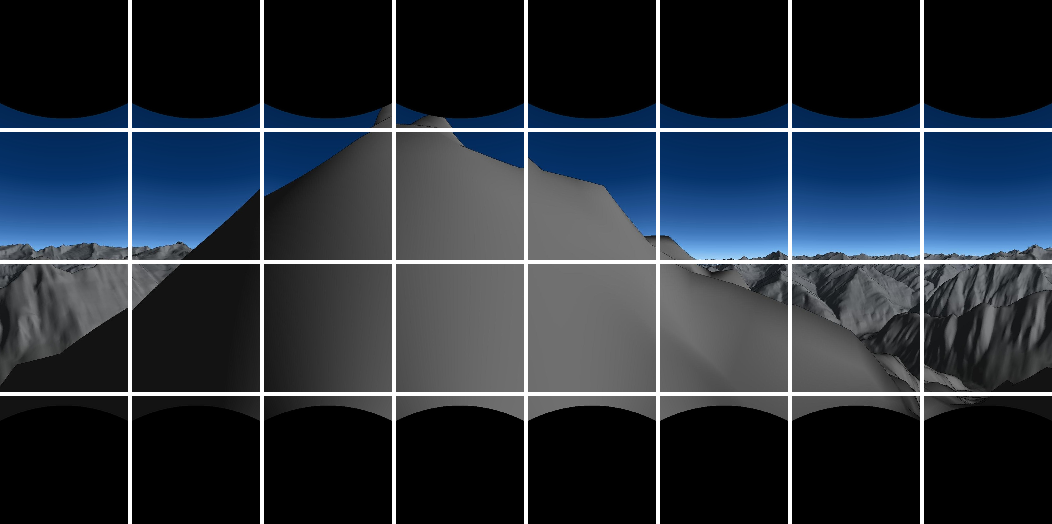}};
\node[lbl, below=1pt of tiles] {Rendered panorama $\mathcal{P}$\\$\rightarrow$ 32 perspective tiles\\($45\dg{\times}45\dg$, $512{\times}512$\,px)};
\node[inner sep=0, label={[lbl]below:Photo $I$ (FoV unknown)}] (query) at (2.5,0.9)
  {\includegraphics[width=1.6cm]{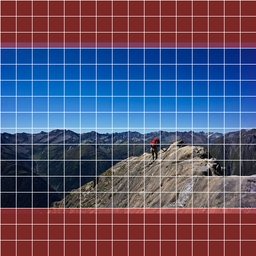}};
\node[lbl, anchor=east, text width=1.95cm, align=right] (note) at (1.62,0.9)
  {Letterboxed;\\\textcolor{red!70!black}{padding}\\\textcolor{red!70!black}{tokens} masked\\as keys ($M$)};

%% ---------------- shared encoder ----------------
\node[enc, text width=1.9cm, minimum height=4.5cm] (E) at (4.85,2.35)
  {\textbf{ViT}\\\textbf{Encoder}\\[4pt]PE-Spatial-T\\[4pt]Shared by\\photo and\\tiles,\\fine-tuned};
\draw[arr] (tiles.east) -- (tiles.east -| E.west);
\draw[arr] (query.east) -- (query.east -| E.west);

%% ---------------- positional encodings ----------------
\node[op, text width=2.2cm] (pe_p) at (7.6,3.75) {+ Tile embedding\\+ Sinusoidal pos.\ enc.};
\node[op, text width=2.2cm] (pe_q) at (7.6,0.9) {+ Sinusoidal pos.\ enc.};
\draw[arr] (E.east |- pe_p) -- (pe_p.west);
\draw[arr] (E.east |- pe_q) -- (pe_q.west);
\node[lbl, below=1pt of pe_p] {$32\times1024$ tokens $P$};
\node[lbl, below=1pt of pe_q] {$1024$ tokens $Q$};

%% ---------------- shared bidirectional cross-attention ----------------
\node[att, minimum width=4.9cm, minimum height=4.5cm] (CA) at (11.75,2.35) {};
\node[ttl, anchor=north] at (CA.north) {Shared Cross-Attention};
\node[lbl, anchor=north] at ([yshift=-11pt]CA.north) {One MHA layer, 8 heads, $D{=}192$};
\node[blk, fill=white, text width=4.5cm, font=\sffamily\footnotesize] (ca1) at (11.75,3.2)
  {Panorama $\rightarrow$ photo\\[1pt]$P' = \LN\big(P + \MHA(P,Q,Q;M)\big)$};
\node[blk, fill=white, text width=4.5cm, font=\sffamily\footnotesize] (ca2) at (11.75,1.3)
  {Photo $\rightarrow$ panorama\\[1pt]$Q' = \LN\big(Q + \MHA(Q,P,P)\big)$};
\draw[arr, draw=orange!75!black] ([xshift=-6mm]ca2.north) -- node[lbl, left]{$Q$} ([xshift=-6mm]ca1.south);
\draw[arr, draw=orange!75!black] ([xshift=6mm]ca1.south) -- node[lbl, right]{$P$} ([xshift=6mm]ca2.north);
\draw[arr] (pe_p.east) -- (pe_p.east -| CA.west);
\draw[arr] (pe_q.east) -- (pe_q.east -| CA.west);

%% ---------------- pooling + fusion ----------------
\node[pool, text width=2.4cm, minimum height=4.5cm] (AP) at (15.95,2.35)
  {\textbf{Shared}\\\textbf{Attention}\\\textbf{Pooling}\\[6pt]{\scriptsize$\vect{g}=\sum_i w_i \vect{x}_i$}\\[3pt]{\scriptsize$w=\softmax(\vect{a}^{\!\top}\vect{x})$}};
\draw[arr] (CA.east |- pe_p) -- (AP.west |- pe_p);
\draw[arr] (CA.east |- pe_q) -- (AP.west |- pe_q);
\node[op, text width=1.0cm, minimum height=1.3cm] (cat) at (18.0,2.35) {Concat\\+ LN};
\draw[arr] (AP.east |- pe_p) -| node[lbl, above, pos=0.3]{$\vect{g}_P$} (cat.north);
\draw[arr] (AP.east |- pe_q) -| node[lbl, below, pos=0.3]{$\vect{g}_Q$} (cat.south);

%% ---------------- heads ----------------
\node[head] (hy) at (20.6,3.85) {Yaw $\alpha$: 360 bins};
\node[head] (hp) at (20.6,2.85) {Pitch $\beta$: 180 bins};
\node[head] (hr) at (20.6,1.85) {Roll $\gamma$: 360 bins};
\node[head, dashed, fill=violet!4] (hf) at (20.6,0.85) {FoV $\hfov$: 180 bins\\[-1pt]{\scriptsize(optional FoV head)}};
\foreach \h in {hp,hy,hr,hf}{\draw[arr] (cat.east) -- ++(0.3,0) |- (\h.west);}
\node[lbl, above=1pt of hy] {MLP heads + soft-argmax};

%% ---------------- stage 2 ----------------
\begin{scope}[on background layer]
\node[draw=black!40, dashed, rounded corners=3pt, fit={(note.west |- 0,-0.4) (22.5,-2.3)}, inner sep=0] (s2box) {};
\end{scope}
\node[ttl, anchor=north west] at ([xshift=4pt,yshift=-3pt]s2box.north west) {Optional Stage 2: Zoom-In};
\node[lbl, anchor=north west, text width=3.9cm, align=left] at ([xshift=4pt,yshift=-17pt]s2box.north west)
  {$180\dg$ window centered at $\hat\alpha_1$, resized to $4096{\times}2048$\,px ($2\times$~zoom)};
\node[inner sep=0] (crop) at (5.75,-1.35) {\includegraphics[width=3.0cm]{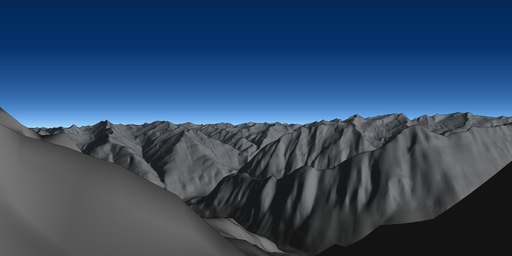}};
\node[enc, fill=cvprblue!8, text width=5.6cm, minimum height=0.8cm, font=\sffamily\small] (net2) at (11.2,-1.35)
  {Same architecture, separate weights, trained on windows centered at simulated first-stage yaw estimates};
\draw[arr] (crop.east) -- (net2.west);
\node[head, text width=4.4cm, align=center, font=\sffamily\small] (y2) at (17.9,-1.35)
  {$\hat\alpha_2 = \wrapop\big(\hat\alpha_1 + \hat\alpha_w / 2\big)$\\[1pt]$\hat\beta_2=r_w\hat\beta_w/2$,\quad $\hat\gamma_2=\hat\gamma_w$\\[1pt]Confidence $\rho = \big|\sum_k p_k e^{\mathrm{i}c_k}\big|$};
\draw[arr] (net2.east) -- (y2.west);
%% the first-stage yaw centers the window (input) and is added back (output)
\draw[arr, densely dotted] (hy.east) -- (22.25,3.85) |- node[lbl, above, pos=0.8]{$\hat\alpha_1$} (y2.east);
\draw[arr, densely dotted] (22.25,-0.2) -- (5.75,-0.2) -- (crop.north);
\end{tikzpicture}}
\vspace{-1.4em}
\caption{\textbf{\method.}
The panorama canvas is resampled into 32 perspective tiles that are encoded, together with the photo, by one pretrained ViT.
Photo and panorama tokens exchange information in a single cross-attention layer whose weights are shared by both directions. The letterbox padding of the photo is excluded from the keys (mask $M$).
MLP heads on the pooled tokens predict distributions over $1\dg$ bins, decoded by a circular (angles) or linear (FoV) soft-argmax.
Dashed parts are optional: the FoV head and the second stage, which uses the first-stage yaw $\hat\alpha_1$ (dotted) to center a $180\dg$ window of the panorama and re-estimates the orientation at $2\times$ magnification.}
\label{fig:architecture}
\vspace{-0.6em}
\end{figure*}

We learn the alignment end-to-end: \method takes the photo and the rendered panorama and directly outputs distributions over yaw, pitch, and roll, and optionally the horizontal FoV.
The task combines four difficulties:
\begin{enumerate*}[(i)]
\item a large modality gap between photographs and untextured DEM renderings,
\item an unknown scale, as the photo covers $5.8\dg$ to more than $110\dg$ of the panorama,
\item a need for high resolution, as distant ridges and peaks occupy few pixels of a $360\dg$ panorama, and
\item limited training data ($\sim\!20\text{k}$ pairs, orders of magnitude below standard vision pretraining).
\end{enumerate*}
To address these within a data-efficient architecture, we resample the panorama into 32 perspective tiles at the native resolution of a small pretrained vision transformer (ViT)~\cite{dosovitskiy2021image}, encode tiles and photo with the \emph{same} backbone, and let their tokens interact in a single cross-attention layer \emph{shared} by both directions~\cite{dekel2024estimating}, followed by attention pooling and binned angular heads (\cref{fig:architecture}).
Because preserving a photo's aspect ratio introduces letterbox borders (covering $31\%$ of photo tokens on average in \gp~\cite{brejcha2017geopose3k,brejcha2018camera}), unmasked cross-attention over-attends to these borders as a shortcut rather than matching terrain geometry. Masking them from the cross-attention keys forces true geometric alignment and halves the median orientation error across benchmarks.
Finally, as a single pass already resolves pitch and roll accurately while yaw error dominates, an optional zoom-in stage refines the prediction on a $180\dg$ panorama window centered on the initial estimate.

To provide the large-scale training data and unified benchmark required for data-driven orientation, we introduce the \dataset (\cref{sec:dataset}). Existing collections such as \gp~\cite{brejcha2017geopose3k} and \lar~\cite{brejcha2020landscapear} provide posed mountain photos, but lack full $360\dg$ terrain renderings and contain noisy automatic annotations. We render $19{,}549$ full $360\dg$ DEM panoramas covering every photo in \gp and \lar and every sequence in \venturi~\cite{porzi2014learning}, manually verify and filter all automatically posed \lar images, and establish unified training and evaluation splits across $22{,}654$ photos with ground-truth poses and FoVs.

\noindent Our contributions are:
\begin{itemize}
\item \method, to our knowledge the first end-to-end learned method that predicts the 3-DoF orientation of an \emph{uncalibrated} photo from a DEM panorama. Operating without a known FoV, it tolerates clouds, snow, and foreground occlusions that corrupt edge- and skyline-based cues, and runs in $0.8$\,s per query, compared with $2.6$\,s for our reimplementation of VCC-2011-m3D, which is given the ground-truth FoV. On \gp, it lowers the mean/median error from $39.3\dg/3.5\dg$ (CF-VCC-2011, given ground-truth FoV) to $11.9\dg/2.6\dg$, while an auxiliary head estimates the FoV with a median error of $5.4\dg$ (vs.\ $4.5\dg$--$8.7\dg$ for single-image calibration baselines fine-tuned on the \dataset).
\item The \dataset: $19{,}549$ rendered $360\dg$ DEM panoramas for $22{,}654$ photos from \gp, \lar, and \venturi with ground-truth camera positions, orientations, and FoVs. We manually audit the automatic poses of \lar\ (filtering out $12\%$ corrupted or misaligned pairs) and define unified train/val/test splits.
\item A coarse-to-fine zoom-in refinement trained with simulated first-stage errors, reducing the median error from $4.6\dg$ to $2.6\dg$ on \gp and from $4.2\dg$ to $1.8\dg$ on \venturi, with a confidence analysis for selective prediction.
\item A cross-modal attention and shortcut analysis demonstrating that letterbox borders from aspect-ratio preservation act as geometric shortcuts when unmasked. Masking border tokens from the cross-attention keys forces terrain matching, cutting single-pass median error from $9.2\dg$ to $4.6\dg$ on \gp and from $8.5\dg$ to $4.2\dg$ on \venturi.
\end{itemize}

% Original below: 
%\noindent Our contributions are:
%\begin{itemize}
%\item \method, to our knowledge the first end-to-end learned method that predicts the 3-DoF orientation of an uncalibrated photo from a DEM panorama, optionally together with its FoV. Without knowing the FoV, it lowers the mean/median error on \gp from $39.3\dg/3.5\dg$ (CF-VCC-2011, ground-truth FoV) to $11.9\dg/2.6\dg$.
%\item The \dataset: $19{,}549$ rendered $360\dg$ panoramas for $22{,}654$ photos of \gp, \lar and \venturi with their ground-truth orientation, FoV and camera position, manually curated training data and our splits, on which learned methods and alignment pipelines can be trained and compared.
%\item Padding analysis: without a mask, panorama tokens attend to the letterbox padding of the photo. With the mask, no panorama token attends to it, yet the padding still receives almost half of the attention-pooling weight. Removing the padding from the pooling, or the mask at test time, changes the mean error on \gp by at most $0.8\dg$.
%\item A zoom-in refinement trained with simulated first-stage errors, with a median error of $2.6\dg$ on \gp and $1.8\dg$ on \venturi~\cite{porzi2014learning} (one-stage: $4.6\dg$ and $4.2\dg$), and an analysis of its confidence for selective prediction.
%\end{itemize}

\section{Related Work}
\label{sec:related}

\paragraphdot{Photo-to-terrain alignment}
Registering photos to DEMs has a long history~\cite{brejcha2017survey}. Many methods match the skyline detected in the photo with the horizon rendered from the terrain~\cite{naval1997estimating,baatz2012large,chen2015camera,saurer2016image}, some with user assistance, such as a manually traced skyline~\cite{tzeng2013user} or user-guided sky segmentation~\cite{saurer2016image}, and mobile AR systems refine the orientation of the device sensors by aligning detected mountain profiles with the rendered terrain~\cite{porzi2017automatic,fedorov2016framework}.
Such methods degrade when the skyline is occluded, outside the photo, or too flat to be distinctive~\cite{brejcha2018camera}. Baatz \etal~\cite{baatz2012leveraging} match semantic image labels with topographic maps.
As the initialization of m3D~\cite{baboud2011automatic}, CF-VCC-2011~\cite{brejcha2018camera} is the most accurate published pipeline on \venturi~\cite{porzi2014learning} that takes no orientation estimate from the device sensors as input, while on \gp~\cite{brejcha2017geopose3k} only variants without m3D have been reported.
\method needs neither the FoV nor detected edges or segments.

\paragraphdot{Cross-modal geo-localization}
LandscapeAR~\cite{brejcha2020landscapear} matches learned local descriptors between photos and textured terrain renderings, followed by PnP with a known FoV, and CrossLocate~\cite{tomesek2022crosslocate} retrieves rendered views, recovering the yaw only up to the angular sampling of the database.
Cross-view methods estimate the position and azimuth of ground images in aerial imagery~\cite{vo2016localizing,shi2020where,lentsch2023slicematch,shi2023boosting,xia2023convolutional} or 2D maps~\cite{sarlin2023orienternet}, mostly for level cameras with known intrinsics, and global geo-localization~\cite{hays2008im2gps,weyand2016planet} predicts coordinates only. \method complements them.

\paragraphdot{Learned matching and relative rotation}
Dense matchers~\cite{sun2021loftr,edstedt2024roma,edstedt2025romav2} and 3D foundation models~\cite{wang2024dust3r,leroy2024grounding,wang2025vggt} recover correspondences and relative poses between photographs, MatchAnything~\cite{he2025matchanything} extends dense matching to cross-modal pairs, and MeshLoc~\cite{panek2022meshloc} matches photos to mesh renderings for localization.
Closest in spirit are networks that estimate the relative rotation of two images with little or no overlap~\cite{cai2021extreme,dekel2024estimating,bezalel2025extreme}, some, like ours, as distributions over discrete angle bins~\cite{cai2021extreme,bezalel2025extreme}.
In our setting, the reference is a $360\dg$ panorama in another modality, the photo covers an unknown fraction of it, and the FoV is an output. Xiao \etal~\cite{xiao2012recognizing} place photos coarsely in category-level panoramas of the same modality.

\paragraphdot{Single-image calibration}
The focal length, and in some methods the gravity direction, can be predicted from one image by regression or classification~\cite{workman2015deepfocal,holdgeoffroy2018perceptual}, from perspective~\cite{jin2023perspective}, incidence~\cite{zhu2023tame} or ray fields (AnyCalib~\cite{tiradogarin2025anycalib}), by optimization on top of learned fields (GeoCalib~\cite{veicht2024geocalib}), or by 3D foundation models~\cite{wang2025vggt,piccinelli2024unidepth,bochkovskii2025depthpro,wang2025moge}. UprightNet~\cite{xian2019uprightnet} predicts pitch and roll.
None of them recovers the yaw, which requires a reference. We compare with them for FoV estimation.

\paragraphdot{Panoramic representations and padding}
Like tangent images~\cite{eder2020tangent}, our tiling resamples the sphere into perspective patches, whereas spherical networks~\cite{cohen2018spherical,coors2018spherenet,carlsson2024healswin} operate on the sphere itself (equirectangular or HEALPix grids).
Uninformative tokens are known to attract attention as sinks~\cite{xiao2024efficient,gu2025attention} or as high-norm artifacts~\cite{darcet2024vision}, which motivates our padding analysis and sink-token experiments.

\section{Method}
\label{sec:method}

\subsection{Problem Setup}
\label{sec:setup}
The input is a photograph $I$ with unknown intrinsics and a $360\dg$ panorama $\mathcal{P}$ rendered from a DEM at the camera position, which is known from a geotag or from geo-localization~\cite{tomesek2022crosslocate}.
The panorama is an untextured, shaded rendering of the terrain with a synthetic sky that covers the full $360\dg$ of azimuth (\cref{fig:teaser,sec:dataset}).
We seek the camera rotation $\vect{R}=\vect{R}_x(\gamma)\,\vect{R}_y(\beta)\,\vect{R}_z(\alpha)$ with yaw $\alpha\in[-180\dg,180\dg)$ about the vertical axis, pitch $\beta\in[-90\dg,90\dg]$ about the horizontal camera axis and roll $\gamma\in[-180\dg,180\dg)$ about the viewing direction, named as in \gp~\cite{brejcha2017geopose3k}, and the horizontal FoV $\hfov$ of the photo.
As in~\cite{brejcha2018camera,porzi2017automatic}, the orientation error is the geodesic distance
\begin{equation}
  e(\vect{R},\hat{\vect{R}}) = \arccos\!\Big(\tfrac{1}{2}\big(\operatorname{tr}(\vect{R}^{\top}\hat{\vect{R}})-1\big)\Big).
  \label{eq:error}
\end{equation}

\subsection{Encoding Photo and Panorama}
\label{sec:encoding}
\paragraphdot{Resizing and tiling}
The photo is resized to $512{\times}512$\,px and the panorama to a $4096{\times}2048$\,px canvas, both with preserved aspect ratio and zero padding, so that ridges keep their shape.
We resample the canvas into $32$ perspective tiles of $45\dg{\times}45\dg$ and $512{\times}512$\,px, in $4$ rows and $8$ columns, by the gnomonic projection, \ie, the perspective projection of the sphere onto a tangent plane.
The FoV is never needed: the scale of the photo relative to the panorama is inferred by the attention, not imposed by resampling.

\paragraphdot{Shared encoder}
A single ViT encoder, the tiny variant PE-Spatial-T of the spatially aligned Perception Encoder~\cite{bolya2025perception}, with patch size $16$ and width $D{=}192$, encodes the photo and all tiles, producing $1024$ tokens per image, \ie, $1024$ photo tokens $Q$ and $32{,}768$ panorama tokens $P$.
The encoder is fine-tuned and shared by both modalities, which places them in one embedding space, where the attention can compare them directly, as in Siamese networks~\cite{bromley1993signature}.
Panorama tokens receive a learned embedding of their tile index plus a sinusoidal embedding~\cite{vaswani2017attention} of the patch index within the tile. Photo tokens receive the sinusoidal embedding only.

\subsection{Padding-Aware Bidirectional Cross-Attention}
\label{sec:crossattn}
After separate input layer normalizations (LN), photo and panorama
tokens interact in one multi-head attention layer
$\mathrm{MHA}(\text{queries}, \text{keys}, \text{values};\ \text{key mask})$
with 8 heads whose weights are shared by both directions:
\begin{align}
  P' &= \mathrm{LN}_P\bigl(P + \mathrm{MHA}(P, Q, Q;\, M)\bigr), \label{eq:ca1} \\
  Q' &= \mathrm{LN}_Q\bigl(Q + \mathrm{MHA}(Q, P, P)\bigr). \label{eq:ca2}
\end{align}
Panorama tokens query the photo for matching structures such as ridges, peaks or valleys, and photo tokens query the panorama for the location of their content.

\begin{figure*}[t]
\centering
\includegraphics[width=\textwidth]{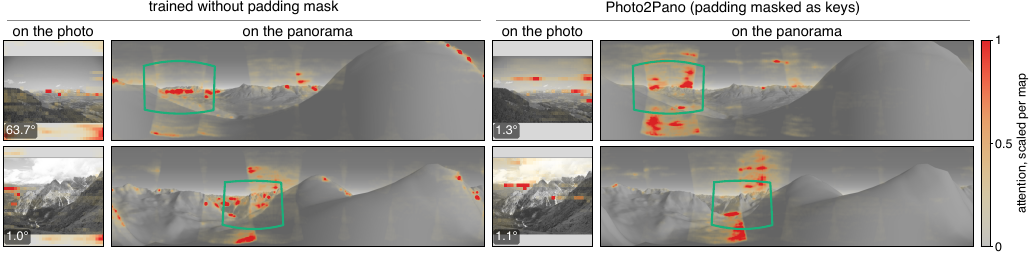}
\vspace{-1.8em}
\caption{\textbf{Cross-attention maps} of the model trained without padding mask (left) and of \method (right) on two \gp test photos. On the photo: attention of all panorama tokens, averaged over tokens and heads. On the panorama ($360\dg$ band of the canvas): attention of the non-padding photo tokens, re-projected from the tiles. Green: ground-truth outline of the photo. Images in grayscale, with the padding of the photo in light gray. Colors are relative to each map: values below its median are transparent and its highest $0.5\%$ are red (color scale on the right). Selected examples, including a failure of the model without mask (top). Without the mask, the attention on the photo concentrates on the padding band (zero for \method, where the padding is masked). On average, both models concentrate the attention on the panorama on the region of the photo (supplementary material). Numbers: orientation errors.}
\label{fig:attention}
\end{figure*}

\paragraphdot{Padding mask}
On the \gp test split, $99.6\%$ of the resized photos contain padding.
The padding patches contain no image content (their tokens are contextualized by the unmasked self-attention of the encoder), yet a model trained without a mask attends to them more than to content: on $40$ random test photos, they cover $30.4\%$ of the photo tokens but receive $37.9\%$ of the panorama-to-photo attention, more than their share on $92\%$ of the photos (see also \cref{fig:attention}).
We therefore exclude the photo tokens that overlap the padding from the keys of \cref{eq:ca1} (key-padding mask $M$). 
In \cref{eq:ca2} and in the pooling, the padding tokens are treated like all other photo tokens.
They thus still enter the photo pooling, where they receive $47\%$ of the photo pooling weight at a $30\%$ token share, so we tested whether they should be excluded there too: excluding them at test time raises the \gp error only from $16.0\dg/4.6\dg$ to $16.5\dg/4.9\dg$ (paired Wilcoxon $p=0.008$, supplementary material), and excluding them during training is worse (\cref{sec:ablations}).

\subsection{Pooling and Angular Heads}
\label{sec:heads}
A shared, simplified attention pooling~\cite{ilse2018attention} with a learned vector $\vect{a}$ summarizes each modality, $\vect{g}_X=\sum_i w_i\vect{x}_i$ with $w=\softmax_i(\vect{a}^{\top}\vect{x}_i)$ over the tokens $\vect{x}_i$ of $X\in\{P',Q'\}$.
The concatenation $\vect{z}=\LN([\vect{g}_P;\vect{g}_Q])\in\R^{2D}$ is fed to one two-layer MLP per output, which predicts logits over $1\dg$ bins: $360$ for yaw, $180$ for pitch and $360$ for roll.

\paragraphdot{Circular soft-argmax}
Predicting a distribution over bins avoids regressing an angle directly, whose wrap-around is discontinuous~\cite{zhou2019continuity}, and its spread can serve as a confidence (\cref{sec:refine}), although it is not supervised.
For sub-bin precision and a loss on the decoded angle, we decode the probabilities $p_k$ of bins with centers $c_k$ by the circular mean $\hat\phi = \atantwo\big(\sum_k p_k \sin c_k, \sum_k p_k \cos c_k\big)$.

\paragraphdot{Loss}
For each angle $\phi\in\{\alpha,\beta,\gamma\}$ with period $\Pi_\phi$ ($360\dg$ for yaw and roll, $180\dg$ for pitch), we apply the Huber loss $H_\delta$~\cite{huber1964robust} (smooth-$L_1$ form) with $\delta=3\dg$ to the wrapped difference, $\mathcal{L}_\phi = H_\delta\big(\big|\big((\hat\phi-\phi+\Pi_\phi/2) \bmod \Pi_\phi\big)-\Pi_\phi/2\big|\big)$, and average the three terms into $\mathcal{L}_{\mathrm{ori}}$.

\paragraphdot{Optional FoV head}
The variant with FoV head adds a fourth head with $180$ bins for $\hfov$, decoded by the linear expectation $\hat\hfov=\sum_k p_k c_k$.
It is trained with $\mathcal{L}_{\mathrm{fov}} = H_\delta(\hat\hfov-\hfov) + 0.1\,\mathrm{CE}\big(\vect{p}, \mathcal{N}(\hfov,2\dg)\big)$, where the cross-entropy to a Gaussian target, as in label distribution learning~\cite{gao2017deep}, favors a single sharp mode. The total loss is $\mathcal{L}_{\mathrm{ori}}+0.25\,\mathcal{L}_{\mathrm{fov}}$.

\subsection{Optional Zoom-In Refinement}
\label{sec:refine}
After one pass, the pitch and roll errors are small (medians of $1.13\dg$ and $0.55\dg$ on \gp), as both vary little in the data, but the yaw error is not (median $4.0\dg$, mean $15.4\dg$): the yaw requires finding the photo along $360\dg$ of terrain.
Given the first-stage yaw $\hat\alpha_1$, we cut a window of width $\omega=180\dg$ centered at $\hat\alpha_1$ and at zero elevation (the vertical center of the canvas), wrapping around the $360\dg$ seam, and resize it to $4096{\times}2048$\,px.
A second network of the same architecture thus sees the terrain at $s=360\dg/\omega=2$ times the angular resolution of the first stage.
It is trained to predict the angles in the frame of the window, whose center yaw we denote by $\alpha_c$ ($\hat\alpha_1$ at test time, simulated in training, see below): from the ground truth $(\alpha,\beta,\gamma)$, the training labels are $\alpha_w=\wrapop\big(s(\alpha-\alpha_c)\big)$, where $\wrapop$ maps an angle to $[-180\dg,180\dg)$, $\beta_w=s\beta/r_w$, where $r_w$ is the fraction of the canvas width covered by the panorama ($1$ on \gp, supplementary material), and $\gamma_w=\gamma$, as the zoom does not change the roll, so that the labels use the same bins as in the first stage.
At test time, the predictions $\hat\alpha_w$, $\hat\beta_w$ and $\hat\gamma_w$ of the second network are converted back by the inverse mapping to $\hat\alpha_2=\wrapop(\hat\alpha_1+\hat\alpha_w/s)$, $\hat\beta_2=r_w\hat\beta_w/s$ and $\hat\gamma_2=\hat\gamma_w$.
The second network does not share weights with the first: like the first stage, it starts from the pretrained encoder with all other layers randomly initialized, which is better than initializing it from the first stage (\cref{sec:exp_refine}).

\paragraphdot{Training with simulated first-stage errors}
At test time, the window is centered on the first-stage yaw, which has errors. We therefore train on windows centered at $\alpha_c=\alpha+\Delta$, where the random offset $\Delta$ simulates these errors, as pose refiners are trained on randomly perturbed initial poses~\cite{li2018deepim}.
The magnitude $|\Delta|$ is drawn from a mixture of $|\mathcal{N}(0,6\dg)|$ ($55\%$), $\mathcal{U}(6\dg,45\dg)$ ($30\%$) and $\mathcal{U}(45\dg,75\dg)$ ($15\%$) with a random sign (mean $|\Delta|\approx19\dg$), and clipped to $|\Delta|\le\min\big(75\dg,(\omega-\hfov)/2\big)$ so that the photo lies inside the window. We generate six augmented windows per panorama.

\paragraphdot{Confidence}
The mean resultant length~\cite{mardia2000directional} $\rho=|\sum_k p_k e^{\mathrm{i}c_k}|\in[0,1]$ of a yaw distribution is $1$ for a sharp mode and $0$ for a uniform one.
Optionally, it can reject uncertain predictions (selective prediction~\cite{geifman2017selective}) or keep the first-stage yaw when the second-stage confidence $\rho_2$ is below a threshold $\tau$ (gating, see \cref{sec:exp_refine}).

\section{The Photo2Pano Dataset}
\label{sec:dataset}

Learning the alignment requires photos with known orientation and ideally FoV, each paired with a panorama of the terrain around the camera.
\gp~\cite{brejcha2017geopose3k} and \lar~\cite{brejcha2020landscapear}, two public datasets of mountain photos with known camera poses, provide no full panoramas.
We therefore build the \dataset: for each photo of \gp and \lar and for each of the $12$ video sequences of \venturi~\cite{porzi2014learning}, we render a $360\dg$ panorama from a DEM at the camera position, giving $19{,}549$ panoramas for $22{,}654$ photos with ground-truth orientation, FoV and camera position.

\paragraphdot{Panoramas}
The panoramas are untextured, shaded renderings of the terrain with a synthetic sky (\cref{fig:teaser}) on a $4096{\times}2048$\,px canvas.
They cover the full $360\dg$ of azimuth and a band of elevations around the horizon, about $\pm40\dg$ on \gp and more for most \lar and all \venturi panoramas, which suits mountain photos, mostly taken with a small pitch ($|\beta|\le20\dg$ for $97.7\%$ of the \gp test photos, supplementary material).
For \venturi, one panorama per sequence is rendered at the position of its first frame.

\paragraphdot{Curation}
The \gp poses were verified manually ($339$ annotated by hand, the others semi-automatically~\cite{brejcha2017geopose3k}). Those of \lar were estimated automatically, and only its test sets were inspected manually~\cite{brejcha2020landscapear}.
We inspected all \lar pairs manually and removed $2{,}004$ unusable ones from training (\eg, close-ups without terrain).

\paragraphdot{Splits}
The training set comprises the training and validation splits of \gp~\cite{brejcha2018camera}, the $196$ photos of its CH1 subset~\cite{saurer2016image,brejcha2017geopose3k}, which Brejcha and \v{C}ad\'ik~\cite{brejcha2018camera} hold out from these splits as a separate test set, and the remaining \lar photos, $17{,}017$ pairs in total.
The \gp splits are geographically disjoint~\cite{brejcha2018camera} and \lar was built to avoid the \gp test area~\cite{brejcha2020landscapear}.
None of the training photos occurs in the \gp test split: no Flickr ID or file name is shared, and the most similar pairs by cosine distance of DINOv2-B~\cite{oquab2024dinov2} embeddings, which we inspected visually, are not duplicates.
We test on the standard \gp test split~\cite{brejcha2018camera} ($516$ photos, FoV from $5.8\dg$ to $112.6\dg$, pitch from $-30.0\dg$ to $44.7\dg$) and on \venturi ($3{,}117$ frames of $640{\times}480$\,px, a FoV of $57.9\dg$ and pitches from $-4.9\dg$ to $11.5\dg$). In the following, \gp and \venturi denote these two test sets.
\venturi was recorded in clear weather with the skyline visible in all frames, the favorable case for skyline- and edge-based alignment, and two sequences contain rolls of up to $18\dg$, whereas the \gp test rolls stay within $\pm3.6\dg$. In both test sets, the yaws cover the full circle.
We release the panoramas, the ground truth and our splits, including the removed \lar pairs (supplementary material).

\section{Experiments}
\label{sec:experiments}

\subsection{Experimental Setup}
\label{sec:impl}
We train on the training set of the \dataset, with photometric augmentations and joint horizontal flips of photo and panorama, which negate yaw and roll (supplementary material).
A random $10\%$ of the augmented samples is used to monitor training. Since it shares photos with the training set, we evaluate the last epoch of each run (earlier checkpoints only where stated), and without a clean validation set, development decisions were informed by test results. 
To test whether overlap matters, we retrained the first stage for $15$ epochs on the same augmented data, once with the overlapping split and once with a photo-disjoint split of the same size, and selected each checkpoint by its own validation error. The overlapping validation set underestimates the error ($6.6\dg$ vs.\ $16.6\dg$ mean) but ranks the epochs like the clean one (Spearman $\rho=0.99$), so it remains suitable for selecting checkpoints. On the \gp test photos, the checkpoint selected with the overlapping split (the last epoch) reaches $35.5\dg/26.0\dg$ and the one selected with the photo-disjoint split (epoch $14$) $37.9\dg/27.5\dg$, so the overlap does not hurt, possibly because it trains on more photos ($17{,}017$ vs.\ $15{,}313$).
The first stage is trained for $80$ epochs and the second stage for $50$. Each configuration is trained once with a fixed seed, as a first-stage run takes about $10$ days on four NVIDIA A100 GPUs.
In the two-stage model, the second stage refines the one-stage model (epoch $80$). As it is trained on simulated offsets (\cref{sec:refine}), it can also refine other first stages (\cref{tab:ablation}b).
Inference on an A100 takes $0.22$\,s for the first stage and $0.61$\,s for the second.

\paragraphdot{Metrics}
We report the mean and median orientation error (\cref{eq:error}) and the fraction of images with an error below $1\dg$, $5\dg$, $10\dg$ and $20\dg$.
On \venturi, the mean is taken over all frames, as in~\cite{brejcha2018camera}, and we also report per-sequence means.
The FoV is evaluated by the absolute horizontal FoV error.

\subsection{Comparison with the State-of-the-Art}
\label{sec:exp_sota}

\begin{table}[t]
\centering
\footnotesize
\setlength{\tabcolsep}{2.4pt}
\begin{tabular}{@{}lcrrcccc@{}}
\toprule
Method & FoV & Mean$\downarrow$ & Med.$\downarrow$ & ${<}1\dg$ & ${<}5\dg$ & ${<}10\dg$ & ${<}20\dg$ \\
\midrule
\multicolumn{8}{@{}l}{\emph{Generic matching, released weights}}\\
DUSt3R~\cite{wang2024dust3r}               & -- & 59.29 & 46.24 & 0.0 & 1.2 & 8.9 & 26.2 \\
MASt3R~\cite{leroy2024grounding}           & -- & 61.14 & 46.84 & 0.0 & 1.0 & 7.8 & 24.6 \\
MatchAnything~\cite{he2025matchanything}   & -- & 64.91 & 49.82 & 0.0 & 1.7 & 9.1 & 30.2 \\
\midrule
\multicolumn{8}{@{}l}{\emph{Photo-to-terrain alignment}}\\
VCC-2011-m3D$^\dagger$              & GT & 34.24 & 5.10 & 6.6 & 49.2 & 64.0 & 67.8 \\
CF-VCC-2011~\cite{brejcha2018camera}$^\ddagger$       & GT & 39.30 & 3.50 & {\boldmath${\approx}39$} & 51.6 & 54.1 & 59.5 \\
LandscapeAR~\cite{brejcha2020landscapear}$^\S$        & GT & -- & -- & \textbf{39.0} & 65.0 & 69.0 & -- \\
\midrule
\method, one-stage            & -- & 15.97 & 4.56 & 5.2 & 51.9 & 72.1 & 81.0 \\
\quad + FoV head & -- & 19.62 & 9.22 & 1.7 & 30.6 & 52.5 & 75.8 \\
\method, two-stage            & -- & \textbf{11.90} & \textbf{2.62} & 11.8 & \textbf{74.8} & \textbf{85.5} & \textbf{89.7} \\
\quad + FoV head & -- & 15.67 & 4.37 & 5.6 & 55.8 & 73.1 & 85.9 \\
\bottomrule
\end{tabular}
\vspace{-0.5em}
\caption{\textbf{Orientation on the \gp test split} (errors in degrees, accuracies in \%). FoV: ground-truth (GT) FoV given to the method. Except for CF-VCC-2011 and LandscapeAR (published results), all methods, including ours, are evaluated by us on the panoramas of the \dataset. A constant orientation (an oracle: the yaw with the lowest mean error, median pitch and zero roll) gives $79.1\dg/75.6\dg$.
One-stage: \method after $80$ epochs. Two-stage: the one-stage model followed by the second stage trained from scratch. + FoV head: the one-stage model with FoV head (epoch $80$), in the two-stage row followed by a second stage fine-tuned from it that also refines the FoV (supplementary material).
$^\dagger$Our reimplementation of VCC-2011-m3D~\cite{baboud2011automatic} (supplementary material).
$^\ddagger$Read from the published cumulative error curve~\cite{brejcha2018camera}.
$^\S$Published accuracies at $1\dg$, $5\dg$ and $9\dg$ (not $10\dg$), with textured renderings~\cite{brejcha2020landscapear}.}
\label{tab:sota}
\end{table}

\begin{table*}[t]
\centering
\footnotesize
\setlength{\tabcolsep}{3.7pt}
\begin{tabular}{@{}lc|cccccccccccc|cc@{}}
\toprule
Method & FoV & F1 & F2 & F3 & F4 & F5 & F6 & J1 & J2 & J3 & J4 & J5 & J6 & Mean$\downarrow$ & Med.$\downarrow$ \\
\midrule
CF-VCC-2011~\cite{brejcha2018camera}           & GT & \textbf{0.93} & \textbf{0.67} & 85.68 & \textbf{1.09} & 21.18 & 2.45 & \textbf{1.85} & \textbf{0.93} & 8.32 & 1.42 & 41.65 & 0.75 & 12.42 & -- \\
VCC-2011-m3D~\cite{baboud2011automatic}        & GT & 1.49 & 8.94 & 1.27 & 6.25 & 4.42 & 1.18 & 5.17 & 1.08 & \textbf{0.50} & \textbf{1.18} & 6.29 & 0.66 & 2.88 & -- \\
CF-VCC-2011-m3D~\cite{brejcha2018camera}       & GT & 2.57 & 3.68 & \textbf{1.06} & 1.57 & \textbf{2.68} & \textbf{0.61} & 4.54 & 1.26 & \textbf{0.50} & \textbf{1.18} & 5.24 & \textbf{0.47} & \textbf{1.92} & -- \\
\midrule
\method, one-stage            & -- & 2.05 & 5.66 & 16.10 & 17.68 & 8.78 & 32.61 & 2.29 & 2.93 & 26.98 & 2.90 & 6.25 & 13.70 & 12.68 & 4.23 \\
\method, two-stage            & -- & 1.45 & 1.02 & 13.13 & 12.12 & 4.40 & 16.28 & 2.26 & 2.47 & 25.52 & 1.60 & \textbf{2.08} & 4.85 & 7.43 & 1.78 \\
\method, two-stage + FoV head & -- & 2.40 & 1.90 & 20.93 & 17.81 & 6.96 & 24.01 & 2.83 & 3.27 & 6.76 & 2.87 & 5.03 & 9.09 & 9.54 & 3.08 \\
\bottomrule
\end{tabular}
\vspace{-0.5em}
\caption{\textbf{\venturi.} Mean orientation error per sequence, and mean and median over all $3{,}117$ frames (degrees). Baselines from~\cite{brejcha2018camera} (their high-resolution variants) use the ground-truth FoV, and the m3D variants additionally re-rank candidate rotations by silhouette matching~\cite{baboud2011automatic}. With the help of the device sensors, \cite{porzi2017automatic} reach averages of $9.43\dg$ (sensors only) and $1.23\dg$ (RFNh-HOR, refined by image-to-DEM alignment), as listed in~\cite{brejcha2018camera}.}
\label{tab:venturi}
\vspace{-0.8em}
\end{table*}

\begin{figure*}[t]
\centering
\includegraphics[width=\textwidth]{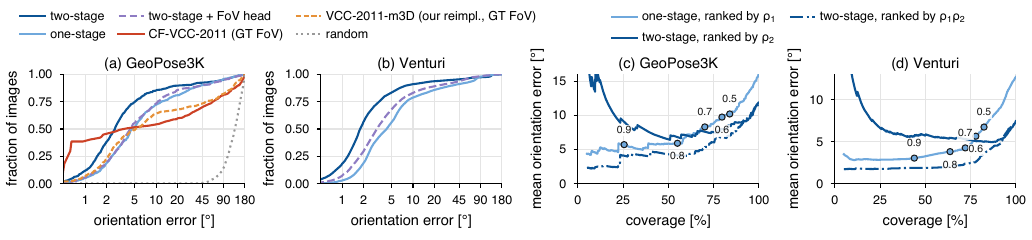}
\vspace{-1.7em}
\caption{\textbf{Cumulative errors and selective prediction.} (a, b) Fraction of images with an orientation error below a threshold (log scale). The CF-VCC-2011 and random curves are digitized from~\cite{brejcha2018camera}. (c, d) Mean error over the most confident fraction of the images (coverage), with the images ranked by the first-stage confidence $\rho_1$, the second-stage confidence $\rho_2$, or their product. Dots mark the thresholds $\tau=0.5$, $0.6$, $0.7$, $0.8$ and $0.9$ on $\rho_1$ of the one-stage model.}
\label{fig:results}
\vspace{-0.4em}
\end{figure*}

\paragraphdot{\gp}
The generic matchers fail on most photos (medians above $46\dg$, \cref{tab:sota}), although they can match a photo to a rendering.
To separate matching from view selection, we match each of $100$ \gp test photos with two views of its panorama: the \emph{ground-truth view}, rendered at the ground-truth orientation and FoV of the photo, and the \emph{selected view}, which the matcher chooses by its own search.
A match is correct if the camera rays through its two pixels differ by at most $5\dg$, \ie, if both pixels show the same terrain point.
On the ground-truth view, $65.0\%$, $87.6\%$ and $54.9\%$ of the matches of MatchAnything~\cite{he2025matchanything}, MASt3R~\cite{leroy2024grounding} and DUSt3R~\cite{wang2024dust3r} are correct, but on the selected view only $23.2\%$, $0.5\%$ and $9.4\%$.
The matchers thus fail mainly in selecting the view, not in matching.
The alignment pipelines, which receive the ground-truth FoV, are very precise when they succeed: LandscapeAR and CF-VCC-2011 place about $39\%$ of the photos within $1\dg$ (ours: $12\%$), and VCC-2011-m3D has a median yaw error of $1.8\dg$ (rotation median: $5.1\dg$, supplementary material). But they fail more often: $31\%$ of the photos are off by more than $9\dg$ for LandscapeAR, about $40\%$ by more than $20\dg$ for CF-VCC-2011 and $32\%$ for VCC-2011-m3D, versus $10\%$ for our two-stage model, which reaches a mean/median error of $11.9\dg/2.6\dg$ without knowing the FoV (\cref{fig:results}a).
This comparison may favor VCC-2011-m3D and CF-VCC-2011, because part of the \gp ground truth~\cite{brejcha2017geopose3k} was obtained semi-automatically with the method of~\cite{baboud2011automatic}, on which both build.
The error of our two-stage model is lowest for the most frequent FoVs of $40\dg$--$60\dg$ and higher for very narrow and very wide photos (supplementary material).
Relative to the horizontal FoV of the photo, its median error is $5.3\%$ on \gp and $3.1\%$ on \venturi, \ie, the predicted outline is typically shifted by about $5\%$ and $3\%$ of the photo width.

\paragraphdot{\venturi}
On \venturi (\cref{tab:venturi}), the two-stage model reaches a mean/median error of $7.4\dg/1.8\dg$ over all frames. Its mean is lower than that of CF-VCC-2011 ($12.4\dg$) and of the orientation from the device sensors alone ($9.4\dg$~\cite{porzi2017automatic,brejcha2018camera}).
CF-VCC-2011 is more accurate on 9 of the 12 sequences but fails on F3 and J5 ($85.7\dg$ and $41.7\dg$), while our largest sequence means are $25.5\dg$ on J3, where $12\%$ of the frames have a first-stage yaw more than $90\dg$ off, and $16.3\dg$ on F6.
The pipelines with m3D verification ($1.9\dg$--$2.9\dg$) and the sensor-initialized RFNh-HOR~\cite{porzi2017automatic} ($1.2\dg$) are more accurate.
The model does not extrapolate to larger rolls: on the $93$ frames with $|\gamma|>5\dg$ (F3, J2, up to $18\dg$), the predicted roll stays within $[-7.9\dg,5.5\dg]$.

\begin{table}[t]
\centering
\footnotesize
\setlength{\tabcolsep}{3.6pt}
\begin{tabular}{@{}lcccc@{}}
\toprule
& \multicolumn{2}{c}{\gp} & \multicolumn{2}{c}{\venturi} \\
\cmidrule(lr){2-3}\cmidrule(lr){4-5}
Variant & Mean$\downarrow$ & Med.$\downarrow$ & Mean$\downarrow$ & Med.$\downarrow$ \\
\midrule
\multicolumn{5}{@{}l}{\emph{(a) Padding and attention sinks, one stage}}\\
\method (key padding mask) & 15.97 & \textbf{4.56} & \textbf{12.68} & 4.23 \\
\quad checkpoint of epoch 50 & 16.99 & 5.91 & 18.29 & 5.03 \\
\quad checkpoint of epoch 25 & 17.01 & 7.79 & 23.64 & 9.88 \\
\quad evaluated without the mask & \textbf{15.24} & 4.64 & 12.77 & \textbf{4.17} \\
\quad + padding masked in pooling & 18.68 & 6.45 & 21.05 & 5.10 \\
\quad + panorama padding masked & 20.40 & 10.01 & 28.21 & 11.70 \\
\quad + 1 sink token & 18.83 & 5.74 & 15.61 & 5.03 \\
\quad + 8 sink tokens & 108.35 & 112.37 & 100.20 & 99.75 \\
\quad + sink token, masked pooling & 19.40 & 8.36 & 22.55 & 6.69 \\
no padding mask & 18.52 & 9.18 & 16.65 & 8.48 \\
\midrule
\multicolumn{5}{@{}l}{\emph{(b) Second stage}}\\
stage 2 from scratch$^\dagger$ (\method) & 11.90 & 2.62 & \textbf{7.43} & \textbf{1.78} \\
\quad yaw only & 11.95 & \textbf{2.56} & 7.74 & 2.18 \\
\quad yaw only if $\rho_2\ge0.5$ & 12.08 & 2.58 & 9.02 & 2.18 \\
\quad after stage 1 of epoch 25 & \textbf{11.72} & 2.61 & 11.20 & 1.94 \\
stage 2 fine-tuned from stage 1$^\ddagger$ & 12.76 & 4.15 & 16.22 & 2.97 \\
\quad windows from 8K rendering & 12.62 & 3.97 & 15.26 & 2.85 \\
\bottomrule
\end{tabular}
\vspace{-0.5em}
\caption{\textbf{Ablations} (degrees). (a) Variants of the one-stage \method after $80$ epochs unless stated otherwise. (b) Second stages after $50$ epochs, centered on the yaw of the one-stage \method (first row of (a)), trained on windows from the $8192{\times}4096$\,px rendering (8K) and evaluated on windows from the $4096{\times}2048$\,px canvas (4K) unless stated otherwise. $^\dagger$All layers except the pretrained, fine-tuned encoder are randomly initialized. $^\ddagger$Initialized from, and centered on, the first stage of epoch $25$ (third row of (a)), to be compared with the row above.}
\label{tab:ablation}
\vspace{-0.6em}
\end{table}

\subsection{Field-of-View Estimation}
\label{sec:exp_fov}

\begin{table}[t]
\centering
\footnotesize
\setlength{\tabcolsep}{3.6pt}
\begin{tabular}{@{}lcccc@{}}
\toprule
& \multicolumn{2}{c}{zero-shot} & \multicolumn{2}{c}{fine-tuned} \\
\cmidrule(lr){2-3}\cmidrule(lr){4-5}
Method & Med.$\downarrow$ & Mean$\downarrow$ & Med.$\downarrow$ & Mean$\downarrow$ \\
\midrule
Constant FoV (test median, oracle) & 13.47 & 14.39 & -- & -- \\
ParamNet-360Cities~\cite{jin2023perspective} & 12.76 & 15.04 & 8.34 & 10.12 \\
ParamNet-OpenPano~\cite{veicht2024geocalib} & 10.00 & 12.08 & 8.70 & 10.52 \\
GeoCalib~\cite{veicht2024geocalib} & 10.51 & 12.37 & 7.33 & 9.32 \\
VGGT~\cite{wang2025vggt}, photo & 8.90 & 10.53 & 5.32 & 6.52 \\
VGGT~\cite{wang2025vggt}, photo + pano.\ crops & 10.22 & 13.15 & 5.50 & 6.61 \\
AnyCalib-pinhole~\cite{tiradogarin2025anycalib} & \textbf{5.72} & \textbf{6.91} & 4.51 & \textbf{5.34} \\
AnyCalib-generic~\cite{tiradogarin2025anycalib} & 6.17 & 7.44 & \textbf{4.46} & 5.36 \\
\midrule
\method, FoV head & -- & -- & 5.40 & 7.65 \\
\bottomrule
\end{tabular}
\vspace{-0.5em}
\caption{\textbf{Horizontal FoV error on \gp} (degrees). Baselines with their released weights (zero-shot) and fine-tuned on the training set of the \dataset. \method is trained on it. Second-stage FoV branches, which do not improve the FoV on \gp, and \venturi results are in the supplementary material.}
\label{tab:fov}
\vspace{-0.6em}
\end{table}

\Cref{tab:fov} compares the FoV head with single-image calibration methods.
Fine-tuning on the \dataset improves all learned baselines.
\method reaches a median/mean error of $5.4\dg/7.7\dg$: a lower median but a higher mean than zero-shot AnyCalib ($5.7\dg/6.9\dg$), behind fine-tuned AnyCalib ($4.5\dg/5.3\dg$), and far below the best constant FoV (oracle, $13.5\dg/14.4\dg$).
Its predictions are pulled toward typical FoVs, as in a regression to the mean: it overestimates FoVs below $40\dg$ by $4.4\dg$--$5.8\dg$ on average and underestimates the $22$ FoVs above $80\dg$ by $20\dg$.
The FoV head costs orientation accuracy: it raises the one-stage mean/median error from $16.0\dg/4.6\dg$ to $19.6\dg/9.2\dg$ on \gp (paired Wilcoxon $p<10^{-13}$) and from $12.7\dg/4.2\dg$ to $14.4\dg/5.4\dg$ on \venturi.

\subsection{Ablation Study}
\label{sec:ablations}

\emph{Padding (\cref{tab:ablation}a).}
Masking the padding of the photo in the attention keys lowers the median error from $9.2\dg$ to $4.6\dg$ on \gp and from $8.5\dg$ to $4.2\dg$ on \venturi, and the mean error from $18.5\dg$ to $16.0\dg$ and from $16.6\dg$ to $12.7\dg$.
On \gp, the median reduction of $4.6\dg$ is significant (paired Wilcoxon $p<10^{-10}$), but the mean reduction of $2.5\dg$ is less certain, as the mean is dominated by a few large errors ($95\%$ bootstrap interval $[0.2\dg,4.9\dg]$). The masked model does not need the mask at test time: without it, it reaches $15.2\dg/4.6\dg$ on \gp, and $81\%$ of the photos change by less than $1\dg$.
Even then, it gives the padding $23.1\%$ of the panorama-to-photo attention, less than its $30.4\%$ share of the photo tokens (model trained without mask: $37.9\%$). The mask thus seems to act during training, by teaching the model to largely ignore the padding, rather than by blocking it at test time.
Masking the padding also in the pooling during training, or masking the padding of the panorama canvas in \cref{eq:ca2}, is worse on both datasets.
Learnable sink tokens~\cite{xiao2024efficient,darcet2024vision}, appended to the photo tokens and dropped after the cross-attention, do not help: all sink variants are worse than \method on both datasets, and the model with eight did not learn (worse than a constant orientation).
Runs of $5$ epochs with other encoders and unshared layers are in the supplementary material.

\subsection{Analysis of the Refinement}
\label{sec:exp_refine}

The second stage (\cref{tab:ablation}b) improves $71\%$ (\gp) and $85\%$ (\venturi) of the images whose true view lies inside the estimated window.
It cannot recover images whose first-stage yaw is more than $90\dg$ off, as its $180\dg$ window then misses the photo: these $21$ \gp photos ($4.1\%$) and $66$ \venturi frames ($2.1\%$) contribute $5.1\dg$ and $2.4\dg$ to the mean errors of $11.9\dg$ and $7.4\dg$. A further $16$ \gp photos and $159$ \venturi frames have a first-stage yaw error between the largest training offset, $\min\big(75\dg,(\omega-\hfov)/2\big)$, and $90\dg$, and $12$ and $96$ of them end with an error above $20\dg$.
Our second stage also refines the first stage of epoch 25 ($17.0\dg/7.8\dg$): to $11.7\dg/2.6\dg$ on \gp, almost as after epoch 80, but to $11.2\dg/1.9\dg$ instead of $7.4\dg/1.8\dg$ on \venturi, where this first stage is far worse ($23.6\dg/9.9\dg$) and leaves $113$ instead of $66$ frames more than $90\dg$ off.
\emph{Several hypotheses.}
Refining also further peaks of the first-stage yaw distribution would recover $18$ of these $21$ \gp photos if the best result were chosen with the ground truth, but without it we found no reliable way to choose (supplementary material).
\emph{Silhouette verification.}
Started from the two-stage estimate, our VCC-2011-m3D does not improve it. With the ground-truth FoV, its mean/median error on \gp drops from $34.2\dg/5.1\dg$ without initialization (\cref{tab:sota}) to $23.9\dg/4.4\dg$, but this is still higher than the error of the estimate it starts from ($11.9\dg/2.6\dg$).
\emph{Initialization and angles.}
A second stage trained from scratch, apart from the pretrained encoder, is better than one fine-tuned from the first stage of epoch 25, in particular on \venturi ($11.2\dg$ vs.\ $16.2\dg$ mean). Drawing the training offsets from measured first-stage errors instead of the parametric distribution changes the errors by less than $1\dg$ (supplementary material).
The second stage also slightly improves the pitch (mean $1.63\dg\to1.61\dg$ on \gp, $0.76\dg\to0.55\dg$ on \venturi) and the roll ($0.67\dg\to0.65\dg$, $1.27\dg\to0.90\dg$), so we use all three angles, although refining only the yaw gives a slightly lower \gp median ($2.56\dg$).
\emph{Zoom or detail?}
Sharper test windows from the 8K rendering change the errors by less than $1\dg$.
\emph{Confidence.}
Thresholding the confidence of the one-stage model at $\tau=0.8$ keeps $55\%$ of the \gp photos with a mean/median error of $5.9\dg/3.2\dg$, and $64\%$ of the \venturi frames with $3.8\dg/2.9\dg$ (\cref{fig:results}c,d).
The second-stage confidence $\rho_2$ alone ranks poorly, as it cannot detect that the window misses the photo: for images whose first-stage yaw is more than $90\dg$ off, the mean $\rho_2$ is only moderately lower than for the others ($0.57$ vs.\ $0.66$ on \gp), but the mean $\rho_1$ much lower ($0.44$ vs.\ $0.75$). Ranking by the product $\rho_1\rho_2$ fixes this: the most confident half of the images has a mean error of $4.3\dg$ on \gp and $1.9\dg$ on \venturi, vs.\ $6.5\dg$ and $5.8\dg$ when ranked by $\rho_2$.

\section{Limitations and Conclusion}
\label{sec:conclusion}

\paragraphdot{Limitations}
The \dataset comes mostly from the Alps, and both test sets are Alpine, so generalization to other terrain remains to be shown.
The model does not extrapolate to rolls larger than in the nearly level training photos, and its sensitivity to camera position errors is not evaluated.
The FoV head costs orientation accuracy, and its FoV estimates are pulled towards typical FoVs.
Each variant was trained once, \eg, the mask result rests on a single run per model.
Below $1\dg$, FoV-aware methods remain far more precise, and the refinement cannot recover first-stage yaw errors above $90\dg$, where its window misses the photo ($21$ \gp photos, $66$ \venturi frames). Recovering them requires choosing reliably among several first-stage yaw hypotheses, \eg, by a geometric verification.

\paragraphdot{Conclusion}
The \dataset pairs $22{,}654$ mountain photos with rendered $360\dg$ panoramas and their ground truth. Trained on it, \method estimates the orientation and, optionally, the FoV of an uncalibrated photograph from such a panorama.
Masking the letterbox padding in the cross-attention halves the one-stage median error, and the zoom-in stage lowers the mean/median error to $11.9\dg/2.6\dg$ on \gp and $7.4\dg/1.8\dg$ on \venturi.
Without knowing the FoV, \method achieves on \gp the lowest mean and median errors among the methods that report them, at under a second per query.
Its optional FoV head reaches a median/mean FoV error of $5.4\dg/7.7\dg$, compared with $4.5\dg/5.3\dg$ for fine-tuned AnyCalib~\cite{tiradogarin2025anycalib}.

\newcommand{\llmstatement}{We used Claude Opus 5.5 (Anthropic) as a writing and analysis assistant. It edited the text for grammar and wording and drafted parts of it from our earlier write-ups, notes and results. It wrote the plotting scripts of the figures and scripts that compute statistics from our evaluation outputs.}

\iftoggle{cvprfinal}{%
\paragraphdot{Acknowledgements}
This work was supported by the Ministry of Education, Youth and Sports of the Czech Republic through the e-INFRA CZ (ID:90254).
\llmstatement
}{%
\section*{LLM Usage Statement}
\llmstatement
}

{
    \small
    \bibliographystyle{ieeenat_fullname}
    \bibliography{main}

@inproceedings{baboud2011automatic,
  title     = {Automatic Photo-to-Terrain Alignment for the Annotation of Mountain Pictures},
  author    = {Baboud, Lionel and {\v{C}}ad{\'i}k, Martin and Eisemann, Elmar and Seidel, Hans-Peter},
  booktitle = {IEEE Conference on Computer Vision and Pattern Recognition (CVPR)},
  pages     = {41--48},
  year      = {2011}
}

@inproceedings{brejcha2018camera,
  title     = {Camera Orientation Estimation in Natural Scenes Using Semantic Cues},
  author    = {Brejcha, Jan and {\v{C}}ad{\'i}k, Martin},
  booktitle = {International Conference on 3D Vision (3DV)},
  pages     = {208--217},
  year      = {2018}
}

@article{brejcha2017geopose3k,
  title   = {{GeoPose3K}: Mountain Landscape Dataset for Camera Pose Estimation in Outdoor Environments},
  author  = {Brejcha, Jan and {\v{C}}ad{\'i}k, Martin},
  journal = {Image and Vision Computing},
  volume  = {66},
  pages   = {1--14},
  year    = {2017}
}

@article{brejcha2017survey,
  title   = {State-of-the-Art in Visual Geo-Localization},
  author  = {Brejcha, Jan and {\v{C}}ad{\'i}k, Martin},
  journal = {Pattern Analysis and Applications},
  volume  = {20},
  number  = {3},
  pages   = {613--637},
  year    = {2017}
}

@inproceedings{brejcha2020landscapear,
  title     = {{LandscapeAR}: Large Scale Outdoor Augmented Reality by Matching Photographs with Terrain Models Using Learned Descriptors},
  author    = {Brejcha, Jan and Luk{\'a}{\v{c}}, Michal and Hold-Geoffroy, Yannick and Wang, Oliver and {\v{C}}ad{\'i}k, Martin},
  booktitle = {European Conference on Computer Vision (ECCV)},
  pages     = {295--312},
  year      = {2020}
}

@article{porzi2017automatic,
  title   = {An Automatic Image-to-{DEM} Alignment Approach for Annotating Mountains Pictures on a Smartphone},
  author  = {Porzi, Lorenzo and Rota Bul{\`o}, Samuel and Lanz, Oswald and Valigi, Paolo and Ricci, Elisa},
  journal = {Machine Vision and Applications},
  volume  = {28},
  pages   = {101--115},
  year    = {2017},
  number = {1--2}
}

@inproceedings{baatz2012large,
  title     = {Large Scale Visual Geo-Localization of Images in Mountainous Terrain},
  author    = {Baatz, Georges and Saurer, Olivier and K{\"o}ser, Kevin and Pollefeys, Marc},
  booktitle = {European Conference on Computer Vision (ECCV)},
  pages     = {517--530},
  year      = {2012}
}

@inproceedings{baatz2012leveraging,
  title     = {Leveraging Topographic Maps for Image to Terrain Alignment},
  author    = {Baatz, Georges and Saurer, Olivier and K{\"o}ser, Kevin and Pollefeys, Marc},
  booktitle = {International Conference on 3D Imaging, Modeling, Processing, Visualization \& Transmission (3DIMPVT)},
  pages     = {487--492},
  year      = {2012}
}

@article{saurer2016image,
  title   = {Image Based Geo-Localization in the {Alps}},
  author  = {Saurer, Olivier and Baatz, Georges and K{\"o}ser, Kevin and Ladick{\'y}, {\v{L}}ubor and Pollefeys, Marc},
  journal = {International Journal of Computer Vision},
  volume  = {116},
  number  = {3},
  pages   = {213--225},
  year    = {2016}
}

@inproceedings{chen2015camera,
  title     = {Camera Geolocation from Mountain Images},
  author    = {Chen, Yi and Qian, Gang and Gunda, Kiran and Gupta, Himaanshu and Shafique, Khurram},
  booktitle = {International Conference on Information Fusion (FUSION)},
  pages     = {1587--1596},
  year      = {2015}
}

@inproceedings{tzeng2013user,
  title     = {User-Driven Geolocation of Untagged Desert Imagery Using Digital Elevation Models},
  author    = {Tzeng, Eric and Zhai, Andrew and Clements, Matthew and Townshend, Raphael and Zakhor, Avideh},
  booktitle = {IEEE Conference on Computer Vision and Pattern Recognition Workshops (CVPRW)},
  pages     = {237--244},
  year      = {2013}
}

@inproceedings{naval1997estimating,
  title     = {Estimating Camera Position and Orientation from Geographical Map and Mountain Image},
  author    = {Naval, Prospero C. and Mukunoki, Masayuki and Minoh, Michihiko and Ikeda, Katsuo},
  booktitle = {38th Research Meeting of the Pattern Sensing Group, Society of Instrument and Control Engineers},
  pages     = {9--16},
  year      = {1997}
}

@inproceedings{tomesek2022crosslocate,
booktitle={2022 IEEE/CVF Winter Conference on Applications of Computer Vision (WACV)},   
title={CrossLocate: Cross-modal Large-scale Visual Geo-Localization in Natural Environments using Rendered Modalities},   
year={2022},  
pages={2193-2202},  
doi={10.1109/WACV51458.2022.00225},
  author    = {Tome{\v{s}}ek, Jan and {\v{C}}ad{\'i}k, Martin and Brejcha, Jan},
}

@inproceedings{vo2016localizing,
  title     = {Localizing and Orienting Street Views Using Overhead Imagery},
  author    = {Vo, Nam N. and Hays, James},
  booktitle = {European Conference on Computer Vision (ECCV)},
  pages     = {494--509},
  year      = {2016}
}

@inproceedings{shi2020where,
  title     = {Where Am {I} Looking At? {J}oint Location and Orientation Estimation by Cross-View Matching},
  author    = {Shi, Yujiao and Yu, Xin and Campbell, Dylan and Li, Hongdong},
  booktitle = {IEEE/CVF Conference on Computer Vision and Pattern Recognition (CVPR)},
  pages     = {4063--4071},
  year      = {2020}
}

@inproceedings{sarlin2023orienternet,
  title     = {{OrienterNet}: Visual Localization in {2D} Public Maps with Neural Matching},
  author    = {Sarlin, Paul-Edouard and DeTone, Daniel and Yang, Tsun-Yi and Avetisyan, Armen and Straub, Julian and Malisiewicz, Tomasz and Rota Bul{\`o}, Samuel and Newcombe, Richard and Kontschieder, Peter and Balntas, Vasileios},
  booktitle = {IEEE/CVF Conference on Computer Vision and Pattern Recognition (CVPR)},
  pages     = {21632--21642},
  year      = {2023}
}

@inproceedings{hays2008im2gps,
  title     = {{IM2GPS}: Estimating Geographic Information from a Single Image},
  author    = {Hays, James and Efros, Alexei A.},
  booktitle = {IEEE Conference on Computer Vision and Pattern Recognition (CVPR)},
  year      = {2008},
  pages = {1--8}
}

@inproceedings{weyand2016planet,
  title     = {{PlaNet} -- Photo Geolocation with Convolutional Neural Networks},
  author    = {Weyand, Tobias and Kostrikov, Ilya and Philbin, James},
  booktitle = {European Conference on Computer Vision (ECCV)},
  pages     = {37--55},
  year      = {2016}
}

@inproceedings{sun2021loftr,
  title     = {{LoFTR}: Detector-Free Local Feature Matching with Transformers},
  author    = {Sun, Jiaming and Shen, Zehong and Wang, Yuang and Bao, Hujun and Zhou, Xiaowei},
  booktitle = {IEEE/CVF Conference on Computer Vision and Pattern Recognition (CVPR)},
  pages     = {8918-8927},
  year      = {2021}
}

@inproceedings{edstedt2024roma,
  title     = {{RoMa}: Robust Dense Feature Matching},
  author    = {Edstedt, Johan and Sun, Qiyu and B{\"o}kman, Georg and Wadenb{\"a}ck, M{\aa}rten and Felsberg, Michael},
  booktitle = {IEEE/CVF Conference on Computer Vision and Pattern Recognition (CVPR)},
  pages     = {19790--19800},
  year      = {2024}
}

@inproceedings{edstedt2025romav2,
  title     = {{RoMa v2}: Harder Better Faster Denser Feature Matching},
  author    = {Edstedt, Johan and Nordstr{\"o}m, David and Zhang, Yushan and B{\"o}kman, Georg and Astermark, Jonathan and Larsson, Viktor and Heyden, Anders and Kahl, Fredrik and Wadenb{\"a}ck, M{\aa}rten and Felsberg, Michael},
  booktitle = {European Conference on Computer Vision (ECCV)},
  pages     = {664--682},
  year      = {2026}
}

@article{he2025matchanything,
  title   = {Multiple Modalities Image Matching With Large-Scale Pre-Training},
  author  = {He, Xingyi and Yu, Hao and Peng, Sida and Tan, Dongli and Shen, Zehong and Zhou, Xiaowei and Bao, Hujun},
  journal = {IEEE Transactions on Pattern Analysis and Machine Intelligence},
  note    = {Early access; journal version of MatchAnything, arXiv:2501.07556},
  year    = {2026},
  pages  = {1--16}
}

@inproceedings{wang2024dust3r,
  title     = {{DUSt3R}: Geometric {3D} Vision Made Easy},
  author    = {Wang, Shuzhe and Leroy, Vincent and Cabon, Yohann and Chidlovskii, Boris and Revaud, Jerome},
  booktitle = {IEEE/CVF Conference on Computer Vision and Pattern Recognition (CVPR)},
  pages     = {20697--20709},
  year      = {2024}
}

@inproceedings{leroy2024grounding,
  title     = {Grounding Image Matching in {3D} with {MASt3R}},
  author    = {Leroy, Vincent and Cabon, Yohann and Revaud, J{\'e}r{\^o}me},
  booktitle = {European Conference on Computer Vision (ECCV)},
  pages     = {71--91},
  year      = {2024}
}

@inproceedings{wang2025vggt,
  title     = {{VGGT}: Visual Geometry Grounded Transformer},
  author    = {Wang, Jianyuan and Chen, Minghao and Karaev, Nikita and Vedaldi, Andrea and Rupprecht, Christian and Novotny, David},
  booktitle = {IEEE/CVF Conference on Computer Vision and Pattern Recognition (CVPR)},
  year      = {2025},
  pages = {5294--5306}
}

@inproceedings{cai2021extreme,
  title     = {Extreme Rotation Estimation Using Dense Correlation Volumes},
  author    = {Cai, Ruojin and Hariharan, Bharath and Snavely, Noah and Averbuch-Elor, Hadar},
  booktitle = {IEEE/CVF Conference on Computer Vision and Pattern Recognition (CVPR)},
  pages     = {14566--14575},
  year      = {2021}
}

@inproceedings{dekel2024estimating,
  title     = {Estimating Extreme {3D} Image Rotations Using Cascaded Attention},
  author    = {Dekel, Shay and Keller, Yosi and {\v{C}}ad{\'i}k, Martin},
  booktitle = {IEEE/CVF Conference on Computer Vision and Pattern Recognition (CVPR)},
  pages     = {2588--2598},
  year      = {2024}
}

@inproceedings{bezalel2025extreme,
  title     = {Extreme Rotation Estimation in the Wild},
  author    = {Bezalel, Hana and Ankri, Dotan and Cai, Ruojin and Averbuch-Elor, Hadar},
  booktitle = {IEEE/CVF Conference on Computer Vision and Pattern Recognition (CVPR)},
  pages     = {1061--1070},
  year      = {2025}
}

@inproceedings{workman2015deepfocal,
  title     = {{DeepFocal}: A Method for Direct Focal Length Estimation},
  author    = {Workman, Scott and Greenwell, Connor and Zhai, Menghua and Baltenberger, Ryan and Jacobs, Nathan},
  booktitle = {IEEE International Conference on Image Processing (ICIP)},
  pages     = {1369--1373},
  year      = {2015}
}

@inproceedings{holdgeoffroy2018perceptual,
  title     = {A Perceptual Measure for Deep Single Image Camera Calibration},
  author    = {Hold-Geoffroy, Yannick and Sunkavalli, Kalyan and Eisenmann, Jonathan and Fisher, Matthew and Gambaretto, Emiliano and Hadap, Sunil and Lalonde, Jean-Fran{\c{c}}ois},
  booktitle = {IEEE/CVF Conference on Computer Vision and Pattern Recognition (CVPR)},
  pages     = {2354--2363},
  year      = {2018}
}

@inproceedings{jin2023perspective,
  title     = {Perspective Fields for Single Image Camera Calibration},
  author    = {Jin, Linyi and Zhang, Jianming and Hold-Geoffroy, Yannick and Wang, Oliver and Blackburn-Matzen, Kevin and Sticha, Matthew and Fouhey, David F.},
  booktitle = {IEEE/CVF Conference on Computer Vision and Pattern Recognition (CVPR)},
  pages     = {17307--17316},
  year      = {2023}
}

@inproceedings{veicht2024geocalib,
  title     = {{GeoCalib}: Learning Single-Image Calibration with Geometric Optimization},
  author    = {Veicht, Alexander and Sarlin, Paul-Edouard and Lindenberger, Philipp and Pollefeys, Marc},
  booktitle = {European Conference on Computer Vision (ECCV)},
  year      = {2024},
  pages = {1--20}
}

@inproceedings{tiradogarin2025anycalib,
  title     = {{AnyCalib}: On-Manifold Learning for Model-Agnostic Single-View Camera Calibration},
  author    = {Tirado-Gar{\'i}n, Javier and Civera, Javier},
  booktitle = {IEEE/CVF International Conference on Computer Vision (ICCV)},
  pages     = {8044--8055},
  year      = {2025}
}

@inproceedings{xian2019uprightnet,
  title     = {{UprightNet}: Geometry-Aware Camera Orientation Estimation from Single Images},
  author    = {Xian, Wenqi and Li, Zhengqi and Fisher, Matthew and Eisenmann, Jonathan and Shechtman, Eli and Snavely, Noah},
  booktitle = {IEEE/CVF International Conference on Computer Vision (ICCV)},
  pages     = {9973--9982},
  year      = {2019}
}

@inproceedings{cohen2018spherical,
  title     = {Spherical {CNNs}},
  author    = {Cohen, Taco S. and Geiger, Mario and K{\"o}hler, Jonas and Welling, Max},
  booktitle = {International Conference on Learning Representations (ICLR)},
  year      = {2018}
}

@inproceedings{coors2018spherenet,
  title     = {{SphereNet}: Learning Spherical Representations for Detection and Classification in Omnidirectional Images},
  author    = {Coors, Benjamin and Condurache, Alexandru Paul and Geiger, Andreas},
  booktitle = {European Conference on Computer Vision (ECCV)},
  pages     = {525--541},
  year      = {2018}
}

@inproceedings{carlsson2024healswin,
  title     = {{HEAL-SWIN}: A Vision Transformer on the Sphere},
  author    = {Carlsson, Oscar and Gerken, Jan E. and Linander, Hampus and Spie{\ss}, Heiner and Ohlsson, Fredrik and Petersson, Christoffer and Persson, Daniel},
  booktitle = {IEEE/CVF Conference on Computer Vision and Pattern Recognition (CVPR)},
  pages     = {6067--6077},
  year      = {2024}
}

@inproceedings{eder2020tangent,
  title     = {Tangent Images for Mitigating Spherical Distortion},
  author    = {Eder, Marc and Shvets, Mykhailo and Lim, John and Frahm, Jan-Michael},
  booktitle = {IEEE/CVF Conference on Computer Vision and Pattern Recognition (CVPR)},
  pages     = {12426--12434},
  year      = {2020}
}

@inproceedings{vaswani2017attention,
  title     = {Attention Is All You Need},
  author    = {Vaswani, Ashish and Shazeer, Noam and Parmar, Niki and Uszkoreit, Jakob and Jones, Llion and Gomez, Aidan N. and Kaiser, {\L}ukasz and Polosukhin, Illia},
  booktitle = {Advances in Neural Information Processing Systems (NeurIPS)},
  pages = {6000–6010},
  year      = {2017}
}

@inproceedings{dosovitskiy2021image,
  title     = {An Image is Worth 16x16 Words: Transformers for Image Recognition at Scale},
  author    = {Dosovitskiy, Alexey and Beyer, Lucas and Kolesnikov, Alexander and Weissenborn, Dirk and Zhai, Xiaohua and Unterthiner, Thomas and Dehghani, Mostafa and Minderer, Matthias and Heigold, Georg and Gelly, Sylvain and Uszkoreit, Jakob and Houlsby, Neil},
  booktitle = {International Conference on Learning Representations (ICLR)},
  year      = {2021}
}

@inproceedings{bolya2025perception,
  title     = {Perception Encoder: The Best Visual Embeddings Are Not at the Output of the Network},
  author    = {Bolya, Daniel and Huang, Po-Yao and Sun, Peize and Cho, Jang Hyun and Madotto, Andrea and Wei, Chen and Ma, Tengyu and Zhi, Jiale and Rajasegaran, Jathushan and Bangalath, Hanoona and Wang, Junke and Monteiro, Marco and Xu, Hu and Dong, Shiyu and Ravi, Nikhila and Li, Shang-Wen and Doll{\'a}r, Piotr and Feichtenhofer, Christoph},
  booktitle = {Advances in Neural Information Processing Systems (NeurIPS)},
  year      = {2025},
  pages = {67743--67796}
}

@article{oquab2024dinov2,
  title   = {{DINOv2}: Learning Robust Visual Features without Supervision},
  author  = {Oquab, Maxime and Darcet, Timoth{\'e}e and Moutakanni, Th{\'e}o and Vo, Huy V. and Szafraniec, Marc and Khalidov, Vasil and Fernandez, Pierre and Haziza, Daniel and Massa, Francisco and El-Nouby, Alaaeldin and Assran, Mahmoud and Ballas, Nicolas and Galuba, Wojciech and Howes, Russell and Huang, Po-Yao and Li, Shang-Wen and Misra, Ishan and Rabbat, Michael and Sharma, Vasu and Synnaeve, Gabriel and Xu, Hu and J{\'e}gou, Herv{\'e} and Mairal, Julien and Labatut, Patrick and Joulin, Armand and Bojanowski, Piotr},
  journal = {Transactions on Machine Learning Research},
  year    = {2024}
}

@inproceedings{darcet2024vision,
  title     = {Vision Transformers Need Registers},
  author    = {Darcet, Timoth{\'e}e and Oquab, Maxime and Mairal, Julien and Bojanowski, Piotr},
  booktitle = {International Conference on Learning Representations (ICLR)},
  year      = {2024}
}

@inproceedings{xiao2024efficient,
  title     = {Efficient Streaming Language Models with Attention Sinks},
  author    = {Xiao, Guangxuan and Tian, Yuandong and Chen, Beidi and Han, Song and Lewis, Mike},
  booktitle = {International Conference on Learning Representations (ICLR)},
  year      = {2024}
}

@inproceedings{he2016deep,
  title     = {Deep Residual Learning for Image Recognition},
  author    = {He, Kaiming and Zhang, Xiangyu and Ren, Shaoqing and Sun, Jian},
  booktitle = {IEEE Conference on Computer Vision and Pattern Recognition (CVPR)},
  pages     = {770--778},
  year      = {2016}
}

@inproceedings{radosavovic2020designing,
  title     = {Designing Network Design Spaces},
  author    = {Radosavovic, Ilija and Kosaraju, Raj Prateek and Girshick, Ross and He, Kaiming and Doll{\'a}r, Piotr},
  booktitle = {IEEE/CVF Conference on Computer Vision and Pattern Recognition (CVPR)},
  pages = {10425-10433},
  year      = {2020}
}

@inproceedings{zhou2019continuity,
  title     = {On the Continuity of Rotation Representations in Neural Networks},
  author    = {Zhou, Yi and Barnes, Connelly and Lu, Jingwan and Yang, Jimei and Li, Hao},
  booktitle = {IEEE/CVF Conference on Computer Vision and Pattern Recognition (CVPR)},
  pages     = {5738-5746},
  year      = {2019}
}

@article{huber1964robust,
  title   = {Robust Estimation of a Location Parameter},
  author  = {Huber, Peter J.},
  journal = {The Annals of Mathematical Statistics},
  volume  = {35},
  number  = {1},
  pages   = {73--101},
  year    = {1964}
}

@inproceedings{loshchilov2019decoupled,
  title     = {Decoupled Weight Decay Regularization},
  author    = {Loshchilov, Ilya and Hutter, Frank},
  booktitle = {International Conference on Learning Representations (ICLR)},
  year      = {2019}
}

@inproceedings{micikevicius2018mixed,
  title     = {Mixed Precision Training},
  author    = {Micikevicius, Paulius and Narang, Sharan and Alben, Jonah and Diamos, Gregory and Elsen, Erich and Garcia, David and Ginsburg, Boris and Houston, Michael and Kuchaiev, Oleksii and Venkatesh, Ganesh and Wu, Hao},
  booktitle = {International Conference on Learning Representations (ICLR)},
  year      = {2018}
}

@inproceedings{paszke2019pytorch,
  title     = {{PyTorch}: An Imperative Style, High-Performance Deep Learning Library},
  author    = {Paszke, Adam and Gross, Sam and Massa, Francisco and Lerer, Adam and Bradbury, James and Chanan, Gregory and Killeen, Trevor and Lin, Zeming and Gimelshein, Natalia and Antiga, Luca and Desmaison, Alban and K{\"o}pf, Andreas and Yang, Edward and DeVito, Zachary and Raison, Martin and Tejani, Alykhan and Chilamkurthy, Sasank and Steiner, Benoit and Fang, Lu and Bai, Junjie and Chintala, Soumith},
  booktitle = {Advances in Neural Information Processing Systems (NeurIPS)},
  pages     = {8024--8035},
  year      = {2019}
}

@article{buslaev2020albumentations,
  title   = {Albumentations: Fast and Flexible Image Augmentations},
  author  = {Buslaev, Alexander and Iglovikov, Vladimir I. and Khvedchenya, Eugene and Parinov, Alex and Druzhinin, Mikhail and Kalinin, Alexandr A.},
  journal = {Information},
  volume  = {11},
  number  = {2},
  pages   = {125},
  year    = {2020}
}

@inproceedings{fedorov2016framework,
  title     = {A Framework for Outdoor Mobile Augmented Reality and Its Application to Mountain Peak Detection},
  author    = {Fedorov, Roman and Frajberg, Darian and Fraternali, Piero},
  booktitle = {International Conference on Augmented Reality, Virtual Reality and Computer Graphics (AVR)},
  pages     = {281--301},
  year      = {2016}
}

@inproceedings{lentsch2023slicematch,
  title     = {{SliceMatch}: Geometry-Guided Aggregation for Cross-View Pose Estimation},
  author    = {Lentsch, Ted and Xia, Zimin and Caesar, Holger and Kooij, Julian F. P.},
  booktitle = {IEEE/CVF Conference on Computer Vision and Pattern Recognition (CVPR)},
  pages     = {17225--17234},
  year      = {2023}
}

@inproceedings{fervers2023uncertainty,
  title     = {Uncertainty-Aware Vision-Based Metric Cross-View Geolocalization},
  author    = {Fervers, Florian and Bullinger, Sebastian and Bodensteiner, Christoph and Arens, Michael and Stiefelhagen, Rainer},
  booktitle = {IEEE/CVF Conference on Computer Vision and Pattern Recognition (CVPR)},
  pages     = {21621--21631},
  year      = {2023}
}

@inproceedings{shi2023boosting,
  title     = {Boosting 3-{DoF} Ground-to-Satellite Camera Localization Accuracy via Geometry-Guided Cross-View Transformer},
  author    = {Shi, Yujiao and Wu, Fei and Perincherry, Akhil and Vora, Ankit and Li, Hongdong},
  booktitle = {IEEE/CVF International Conference on Computer Vision (ICCV)},
  pages     = {21516--21526},
  year      = {2023}
}

@article{xia2023convolutional,
  title   = {Convolutional Cross-View Pose Estimation},
  author  = {Xia, Zimin and Booij, Olaf and Kooij, Julian F. P.},
  journal = {IEEE Transactions on Pattern Analysis and Machine Intelligence},
  volume  = {46},
  number  = {5},
  pages   = {3813--3831},
  year    = {2024}
}

@inproceedings{xiao2012recognizing,
  title     = {Recognizing Scene Viewpoint Using Panoramic Place Representation},
  author    = {Xiao, Jianxiong and Ehinger, Krista A. and Oliva, Aude and Torralba, Antonio},
  booktitle = {IEEE Conference on Computer Vision and Pattern Recognition (CVPR)},
  pages     = {2695--2702},
  year      = {2012}
}

@inproceedings{zhu2023tame,
  title     = {Tame a Wild Camera: In-the-Wild Monocular Camera Calibration},
  author    = {Zhu, Shengjie and Kumar, Abhinav and Hu, Masa and Liu, Xiaoming},
  booktitle = {Advances in Neural Information Processing Systems (NeurIPS)},
  year      = {2023},
   pages = {45137--45149}
}

@inproceedings{piccinelli2024unidepth,
  title     = {{UniDepth}: Universal Monocular Metric Depth Estimation},
  author    = {Piccinelli, Luigi and Yang, Yung-Hsu and Sakaridis, Christos and Segu, Mattia and Li, Siyuan and Van Gool, Luc and Yu, Fisher},
  booktitle = {IEEE/CVF Conference on Computer Vision and Pattern Recognition (CVPR)},
  pages     = {10106--10116},
  year      = {2024}
}

@inproceedings{bochkovskii2025depthpro,
  title     = {Depth Pro: Sharp Monocular Metric Depth in Less Than a Second},
  author    = {Bochkovskii, Aleksei and Delaunoy, Ama{\"e}l and Germain, Hugo and Santos, Marcel and Zhou, Yichao and Richter, Stephan R. and Koltun, Vladlen},
  booktitle = {International Conference on Learning Representations (ICLR)},
  year      = {2025}
}

@inproceedings{wang2025moge,
  title     = {{MoGe}: Unlocking Accurate Monocular Geometry Estimation for Open-Domain Images with Optimal Training Supervision},
  author    = {Wang, Ruicheng and Xu, Sicheng and Dai, Cassie and Xiang, Jianfeng and Deng, Yu and Tong, Xin and Yang, Jiaolong},
  booktitle = {IEEE/CVF Conference on Computer Vision and Pattern Recognition (CVPR)},
  year      = {2025},
  pages = {5261--5271}
}

@inproceedings{gu2025attention,
  title     = {When Attention Sink Emerges in Language Models: An Empirical View},
  author    = {Gu, Xiangming and Pang, Tianyu and Du, Chao and Liu, Qian and Zhang, Fengzhuo and Du, Cunxiao and Wang, Ye and Lin, Min},
  booktitle = {International Conference on Learning Representations (ICLR)},
  year      = {2025}
}

@inproceedings{ilse2018attention,
  title     = {Attention-Based Deep Multiple Instance Learning},
  author    = {Ilse, Maximilian and Tomczak, Jakub M. and Welling, Max},
  booktitle = {International Conference on Machine Learning (ICML)},
  pages     = {2127--2136},
  year      = {2018}
}

@inproceedings{blum2013smartphone,
  title     = {Smartphone Sensor Reliability for Augmented Reality Applications},
  author    = {Blum, Jeffrey R. and Greencorn, Daniel G. and Cooperstock, Jeremy R.},
  booktitle = {Mobile and Ubiquitous Systems: Computing, Networking, and Services (MobiQuitous 2012)},
  series    = {Lecture Notes of the Institute for Computer Sciences, Social Informatics and Telecommunications Engineering},
  volume    = {120},
  pages     = {127--138},
  publisher = {Springer},
  year      = {2013}
}

@article{couturier2021review,
  title   = {A Review on Absolute Visual Localization for {UAV}},
  author  = {Couturier, Andy and Akhloufi, Moulay A.},
  journal = {Robotics and Autonomous Systems},
  volume  = {135},
  pages   = {103666},
  year    = {2021}
}

@inproceedings{bromley1993signature,
  title     = {Signature Verification Using a ``{Siamese}'' Time Delay Neural Network},
  author    = {Bromley, Jane and Guyon, Isabelle and LeCun, Yann and S{\"a}ckinger, Eduard and Shah, Roopak},
  booktitle = {Advances in Neural Information Processing Systems (NeurIPS)},
  pages     = {737--744},
  year      = {1993}
}

@article{gao2017deep,
  title   = {Deep Label Distribution Learning With Label Ambiguity},
  author  = {Gao, Bin-Bin and Xing, Chao and Xie, Chen-Wei and Wu, Jianxin and Geng, Xin},
  journal = {IEEE Transactions on Image Processing},
  volume  = {26},
  number  = {6},
  pages   = {2825--2838},
  year    = {2017}
}

@inproceedings{porzi2014learning,
  title     = {Learning Contours for Automatic Annotations of Mountains Pictures on a Smartphone},
  author    = {Porzi, Lorenzo and Rota Bul{\`o}, Samuel and Valigi, Paolo and Lanz, Oswald and Ricci, Elisa},
  booktitle = {International Conference on Distributed Smart Cameras (ICDSC)},
  pages     = {1--6},
  year      = {2014}
}

@inproceedings{li2018deepim,
  title     = {{DeepIM}: Deep Iterative Matching for {6D} Pose Estimation},
  author    = {Li, Yi and Wang, Gu and Ji, Xiangyang and Xiang, Yu and Fox, Dieter},
  booktitle = {European Conference on Computer Vision (ECCV)},
  pages     = {695--711},
  year      = {2018}
}

@inproceedings{panek2022meshloc,
  title     = {{MeshLoc}: Mesh-Based Visual Localization},
  author    = {Panek, Vojtech and Kukelova, Zuzana and Sattler, Torsten},
  booktitle = {European Conference on Computer Vision (ECCV)},
  pages     = {589--609},
  year      = {2022}
}

@inproceedings{geifman2017selective,
  title     = {Selective Classification for Deep Neural Networks},
  author    = {Geifman, Yonatan and El-Yaniv, Ran},
  booktitle = {Advances in Neural Information Processing Systems (NeurIPS)},
  pages = {4885–4894},
  year      = {2017}
}

@book{mardia2000directional,
  title     = {Directional Statistics},
  author    = {Mardia, Kanti V. and Jupp, Peter E.},
  publisher = {Wiley},
  year      = {1999}
}
}

\end{document}

\setcounter{page}{1}
\maketitlesupplementary
\renewcommand{\thesection}{\Alph{section}}
\renewcommand{\thetable}{S\arabic{table}}
\renewcommand{\thefigure}{S\arabic{figure}}
\renewcommand{\theequation}{S\arabic{equation}}
\setcounter{section}{0}
\setcounter{table}{0}
\setcounter{figure}{0}
\setcounter{equation}{0}

This document adds details to the main paper.
The main paper is self-contained, and this document is not needed to understand it.
We provide these details for reproducibility, describe the baselines and the dataset more fully, and add analyses that support the main paper.

Sections of this document are lettered, and the numbers of its tables, figures and equations start with ``S''.
All other references point to the main paper.

Besides this document, the supplementary material contains the following files.
\begin{itemize}
\item \texttt{video.mp4}: a narrated video that shows how \method works and gives examples of applications.
\item \texttt{landing\_page.html}: an interactive page that runs offline in a browser. It shows the predictions of the two-stage model on \gp test photos, the cross-attention of both stages and an interactive version of Fig.~\ref{main-fig:architecture}.
\item \texttt{dataset.html}: an interactive map of the \dataset. It shows the camera positions of all pairs, colored by dataset and split. When zoomed in, it also shows the viewing direction and FoV of each photo as a cone.
\item \texttt{code/}: the code for data preparation, training and evaluation, with the trained models of the paper.
\end{itemize}

We use the same names as in the main paper.
\emph{One-stage} is \method after $80$ epochs.
\emph{Two-stage} is the one-stage model followed by the second stage, which is trained from scratch for $50$ epochs.
\emph{Two-stage + FoV head} is the one-stage model with FoV head, followed by a second stage that is fine-tuned from it and also refines the FoV with the offset head (\cref{sec:supp_fov}).
Errors written as $a/b$ are the mean and the median error in degrees, for the orientation and for the FoV.

%% ===========================================================================
\section{Geometry and Conventions}
\label{sec:supp_geometry}

\paragraphdot{Panorama canvas}
All panoramas of the \dataset are cylindrical projections that cover the full $360\dg$ of azimuth.
Each panorama is placed on a canvas of $4096{\times}2048$\,px with its aspect ratio preserved.
The part of the canvas that the panorama does not fill is black padding.

% How much of the canvas is filled depends on the range of elevations that the panorama covers.
% Of the $516$ \gp test panoramas, $479$ cover about $40\dg$ above and below their center and are padded at the top and bottom, and the other $37$ cover about $57.5\dg$ above and below their center and fill the whole canvas.
% Most \lar panoramas and all \venturi panoramas cover an even larger range of elevations.
% They are too tall for the canvas at full width, so they are scaled down and padded on the left and right.

The labels are defined on the panorama \emph{content} and not on the canvas, so the padding does not affect them.
The yaw grows linearly from $-180\dg$ at the left edge of the content to $180\dg$ at its right edge, with $0\dg$ at its center.
In the same way, the pitch is measured from the vertical center of the content, and its scale is set by the width of the content.
Pitch is positive when the camera looks up and negative when it looks down, from $90\dg$ straight up to $-90\dg$ straight down.
Zero roll means that the camera is level.
A positive roll rotates the camera clockwise and a negative roll counterclockwise.

\paragraphdot{Tiling}
The $32$ tiles are extracted with the \texttt{e2p} function of \texttt{pytorch360convert}\footnote{\href{https://github.com/ProGamerGov/pytorch360convert}{\texttt{github.com/ProGamerGov/pytorch360convert}}}.
The tile centers lie at the pitches $-67.5\dg$, $-22.5\dg$, $22.5\dg$ and $67.5\dg$ and at the yaws $-157.5\dg+45\dg k$ for $k=0,\dots,7$.

\paragraphdot{Padding mask}
The padding mask marks the photo tokens that overlap the padding.
A pixel counts as padding if all three color channels are at most $5$ (of $255$).
We scan the resized photo inward from each of its borders.
A row or column of pixels belongs to a padding band if at least $95\%$ of its pixels are padding.
A whole row or column of patches is masked as soon as it overlaps a padding band by at least $2\%$.

\paragraphdot{Refinement window}
The second stage is trained on windows from the 8K rendering, an $8192{\times}4096$\,px canvas that holds the rendering with its aspect ratio preserved.
Unless stated otherwise, test windows are cut from the $4096{\times}2048$\,px canvas (4K).
The window is resized with Lanczos interpolation.
Training windows are stored as JPEG files with quality $95$, and test windows are JPEG-encoded in memory with quality $100$.
For panoramas that do not fill the width of the canvas (most \lar and all \venturi panoramas), the pitch label of the second stage is additionally divided by $r_w$, the fraction of the canvas width that the panorama content covers, and the prediction is multiplied by it at test time.
On the 4K canvas of \gp, the content fills the whole width, so $r_w=1$ and this factor has no effect.

%% ===========================================================================
\section{Implementation Details}
\label{sec:supp_impl}

\Cref{tab:supp_hparams} summarizes the training hyper-parameters.

\begin{table}[!htb]
\centering
\footnotesize
\setlength{\tabcolsep}{4pt}
\renewcommand{\arraystretch}{1.15}
\newcommand{\both}[1]{\multicolumn{2}{>{\raggedright\arraybackslash}p{5.7cm}@{}}{#1}}
\begin{tabular}{@{}>{\raggedright\arraybackslash}p{1.9cm}>{\raggedright\arraybackslash}p{2.8cm}>{\raggedright\arraybackslash}p{2.8cm}@{}}
\toprule
\multicolumn{3}{@{}l}{\emph{Both stages}} \\
\midrule
initialization & \both{pretrained PE-Spatial-T, other layers random$^\ast$} \\
photo input & \both{$512{\times}512$\,px, letterboxed} \\
optimizer & \both{AdamW~\cite{loshchilov2019decoupled}, default betas, weight decay $0.01$} \\
learning rate & \both{$10^{-5}$ encoder, $10^{-4}$ other layers, constant} \\
loss & \both{circular Huber, $\delta=3\dg$ (FoV head: $+\,0.25\,\mathcal{L}_{\mathrm{fov}}$)} \\
precision & \both{mixed~\cite{micikevicius2018mixed} (fp16 autocast, gradient scaling)} \\
batch & \both{$3$ per GPU on four NVIDIA A100 (40\,GB)} \\
time per epoch & \both{about $3$\,h} \\
\midrule
& \emph{Stage 1} & \emph{Stage 2} \\
\midrule
panorama input & canvas $4096{\times}2048$ & $180\dg$ window from 8K \\
samples & $102{,}102$ ($6$ per photo) & $6$ windows per panorama \\
epochs & $80$ & $50$ \\
\bottomrule
\end{tabular}
\caption{\textbf{Training hyper-parameters.} $^\ast$The second stage of \method is trained from scratch. The fine-tuned second stages, including all variants that refine the FoV, start from the first stage, with learning rates of $3{\cdot}10^{-6}$ for the encoder, $3{\cdot}10^{-5}$ for the other layers and $10^{-4}$ for the new FoV modules.}
\label{tab:supp_hparams}
\end{table}

\paragraphdot{Augmentation}
Before training, we create six augmented copies of each training pair.
The photo receives random color changes, implemented with Albumentations~\cite{buslaev2020albumentations}.
These are brightness and contrast changes ($\pm0.25$, applied with probability $p=0.6$), hue, saturation and value shifts ($\pm5$, $\pm15$ and $\pm15$, $p=0.5$), an RGB shift ($\pm20$, $p=0.4$), CLAHE (clip limit $1$ to $4$, $8{\times}8$ tiles, $p=0.3$) and a gamma correction ($80$ to $120$, $p=0.4$).
The padding of the photo is kept black.
With probability $0.5$, the photo and the panorama are flipped horizontally together, which negates the yaw and the roll.

\paragraphdot{Positional encodings}
The learned tile embedding $\vect{e}_t\in\R^{D}$ is added to all $1024$ tokens of tile $t$.
The 1D sinusoidal encoding~\cite{vaswani2017attention} uses the patch index $0,\dots,1023$ inside the tile or the photo, counted row by row.
The positional embeddings of the encoder itself are kept, and its class token is dropped.

\paragraphdot{Heads}
Each head is a two-layer MLP: $\mathrm{Linear}(2D,D)$, ReLU, $\mathrm{Linear}(D,K)$.
It predicts logits over $K$ bins of $1\dg$.
The bin centers are $-179.5\dg,\dots,179.5\dg$ for yaw and roll, $-89.5\dg,\dots,89.5\dg$ for pitch and $0.5\dg,\dots,179.5\dg$ for the FoV.

\paragraphdot{Simulated first-stage errors}
The second stage is trained on windows whose center is shifted from the true yaw by a random offset $\Delta$ (Sec.~\ref{main-sec:refine}).
We set the mixture of the offsets so that the mean of $|\Delta|$ is about $19\dg$.
This value is the mean yaw error of an earlier first-stage model on the \gp test split.

%The second stage of \method is trained only on these simulated windows and never sees first-stage predictions.

The variant ``empirical offsets'' (\cref{tab:supp_refine}) uses measured errors instead of the mixture.
It draws the offsets from the signed yaw errors of the first stage of epoch $50$ on the training panoramas, flips their sign at random and adds small random noise with a standard deviation of $1\dg$.

\paragraphdot{Reproducibility and timing}
\method is implemented in PyTorch~\cite{paszke2019pytorch}.
All runs use fixed random seeds and deterministic cuDNN kernels.
Unless stated otherwise, all runs, including the ablations, use the settings of \cref{tab:supp_hparams}.

On an NVIDIA A100, the first stage takes $218$\,ms per query.
Of this time, $9$\,ms are the preprocessing of the photo and $209$\,ms the network.
The second stage takes $607$\,ms, of which $393$\,ms prepare the window on the CPU and $214$\,ms are the network.
% Both stages together take $0.83$\,s, which is $1.21$ queries per second.
The peak GPU memory at inference is $2.7$\,GB.

%% ===========================================================================
\section{FoV Refinement Branches}
\label{sec:supp_fov}

The one-stage model with FoV head predicts the FoV in one pass.
We tested three branches that refine this estimate in the second stage.
All three extend a second stage that is fine-tuned from the first stage with FoV head (epoch $80$, \cref{tab:supp_hparams}).
Each branch receives the first-stage estimate $\hat\hfov_1$ and outputs a refined estimate $\hat\hfov_2$.

\paragraphdot{Offset head}
The offset head predicts a correction to the first-stage FoV estimate.
The estimate is first normalized, $x=\hat\hfov_1/180\dg$.
It is then expanded by the Fourier encoding $\mathrm{FE}(x)=[x,\sin(2^k\pi x),\cos(2^k\pi x)]_{k=0}^{5}\in\R^{13}$ and mapped by a two-layer MLP to $64$ dimensions.

We use this encoding because a single number would be dominated by the $2D=384$ dimensions of the pooled vector $\vect{z}$.
With the encoding, nearby FoV values receive different but similar codes.
The limit $k\le5$ is a compromise.
Fewer frequencies make the code too smooth, and more frequencies make it oscillate too fast.

The head receives the concatenation of $\vect{z}$ and the $64$-dimensional code.
It predicts logits over $61$ offsets of $1\dg$ in $[-30\dg,30\dg]$.
The output is $\hat\hfov_2=\hat\hfov_1+\mathbb{E}[\text{offset}]$, where the expectation is taken over the predicted distribution.
The last layer is initialized with zeros, so the untrained head returns $\hat\hfov_1$ unchanged.

\paragraphdot{Offset head with own pooling}
This branch uses the same head with a different input.
Instead of the shared pooled vector $\vect{z}$, it pools the cross-attended tokens with a separate attention pooling.
The motivation is that the shared pooling is trained mainly for the orientation and may discard information about the FoV.

\paragraphdot{Ray-field head}
This branch follows the idea of AnyCalib~\cite{tiradogarin2025anycalib}.
It predicts a viewing ray for each patch of the photo and derives the FoV from these rays.

We assume a pinhole camera whose principal point is the center of the photo content.
The photo content is the resized photo without its padding, and $w_c$ is its width.
The focal length is then $f=w_c/(2\tan(\hfov/2))$.
A photo patch whose center is offset by $(u,v)$ from the principal point has the ray $(X,Y,1)=(u/f,v/f,1)$.
As in AnyCalib, we represent this ray by $\vect{m}=\vartheta\,(X,Y)/\lambda$ with $\lambda=\|(X,Y)\|$ and $\vartheta=\arctan\lambda$.
Here $\vartheta$ is the angle between the ray and the optical axis, and $\vect{m}$ is the log-map of the ray at the optical axis.

From the first-stage estimate $\hat\hfov_1$ we compute an initial field $\vect{m}_0$ for all patches.
The branch then sums three inputs: the cross-attended photo tokens $Q'$, a Fourier embedding of $\vect{m}_0$ and an embedding of $\hat\hfov_1$.
Two transformer encoder layers with $4$ heads process this sum.
An output layer, initialized with zeros, predicts a correction $\Delta\vect{m}$ for each patch.
The refined field is $\vect{m}=\vect{m}_0+\Delta\vect{m}$.

The focal length is then computed from the refined field by a formula, without any further learned layers.
For a pinhole camera, a patch at the distance $r=\|(u,v)\|$ from the principal point satisfies $r=f\tan\vartheta$.
We solve this relation for $f$ by least squares over the patches,
\begin{equation}
  f=\frac{\sum_i w_i\, r_i\tan\vartheta_i}{\sum_i w_i \tan^2\vartheta_i}.
  \label{eq:supp_focal}
\end{equation}
The weight $w_i$ is $1$ for patches of the photo content and $0$ for padding patches, so the padding does not influence the result.
Starting from the $f$ of \cref{eq:supp_focal}, we refine it by three Gauss--Newton steps on the angular residual $\vartheta_i-\arctan(r_i/f)$ and convert it to $\hat\hfov_2=2\arctan\big(w_c/(2f)\big)$.

The branch is trained with the $L_1$ distance between $\vect{m}$ and the ground-truth field, as in AnyCalib.
We add $0.1$ times a Huber term with $\delta=1\dg$ on $\hat\hfov_2$.
The whole FoV term has a weight of $0.25$ in the total loss.

There are three differences from AnyCalib.
Our field is predicted per patch and not per pixel.
It is predicted as a correction to an initial field.
And it is predicted from tokens that have attended to the panorama.

\paragraphdot{Simulated first-stage FoV}
During training, the branches do not receive the real first-stage estimate.
They receive a simulated one, $\hat\hfov_1=\hfov+\epsilon$, where the error $\epsilon$ is drawn from a Laplace distribution with zero mean and scale $b$.
The error is clipped to $\pm30\dg$, and the simulated FoV is then clipped to the range from $10\dg$ to $150\dg$.
A new $\epsilon$ is drawn for every sample in every epoch.

We set $b=7.65\dg$, which is the mean FoV error of the first stage on the \gp test split.
A Laplace distribution with this scale also reproduces the median error of the first stage: it predicts $b\ln2=5.3\dg$, and we measured $5.4\dg$.
The value of $b$ is a statistic of the test set.
% It would be cleaner to measure it on training photos that the first stage did not see during training.
However, none of the branches improves the FoV on \gp, so this choice does not affect our conclusions.

%% ===========================================================================
\section{The Photo2Pano Dataset}
\label{sec:supp_data}

\paragraphdot{Panoramas}
% Each panorama is rendered from a DEM at the camera position of its photo.
% It is an untextured, shaded cylindrical panorama with a synthetic sky.
The panoramas are rendered $8192$\,px wide, and their height depends on the range of elevations that they cover.
% For \venturi, one panorama per sequence is rendered at the position of the first frame.
%\TODO{Rendering details, if they can be obtained from whoever rendered the panoramas: DEM source and grid spacing, renderer, camera height above the terrain, maximum view distance, shading and sky model. For \venturi, also how far the camera moves within a sequence. If the details cannot be obtained, cite the source of the renderings instead.}

\paragraphdot{Curation}
The $17{,}017$ training pairs consist of $2{,}594$ \gp photos and $14{,}423$ \lar photos.
% The \gp photos include the $196$ photos of the CH1 subset.

We inspected all $16{,}427$ \lar pairs manually and removed $2{,}004$ of them ($12\%$).
We removed a pair in two cases.
In the first case, the photo cannot be used to estimate the orientation, for example because it is a close-up without terrain.
In the second case, the view of the photo is hidden behind a nearby hill in the rendered panorama.
This typically happens when the camera position or its elevation is slightly wrong.
During the inspection we also noticed near-duplicate photos and a strong bias towards popular peaks such as the Matterhorn.

We checked in two ways that no training photo occurs in the \gp test split.
First, no Flickr ID and no file name is shared between the training photos and the test split.
This check covers the $16{,}724$ training photos and the $461$ test photos that come from Flickr.
Second, we compared all $17{,}017$ training photos with all $516$ test photos by the cosine similarity of their DINOv2-B~\cite{oquab2024dinov2} embeddings.
The highest similarity between a test photo and a training photo is $0.935$.
We inspected the $60$ test photos with the highest similarities visually, each together with its three most similar training photos.
None of these pairs is a duplicate.

\paragraphdot{Angle and FoV distributions}
The training data covers the full range of yaws, but pitch and roll are concentrated around $0\dg$.
In the training pairs, $|\beta|\le20\dg$ holds for $96.8\%$ and $|\gamma|\le5\dg$ for $95.4\%$.
On the \gp test split, $|\beta|\le20\dg$ holds for $97.7\%$ of the photos, and $|\gamma|<3.6\dg$ holds for all of them.
The median FoV of the test split is $51.5\dg$.

\paragraphdot{Released data}
The released \dataset contains all pairs of this work, including the $2{,}004$ removed \lar pairs, which we did not use for training.
The pairs are released without augmentation, and a script of the code release generates the augmented training samples from them.
We continue to curate the dataset, so the released version may differ slightly from the one used in this work.
Together with it, we release our splits, which list the pairs that we used for training, validation and testing.
Each pair consists of the original photo, the original rendered panorama and the ground truth.
The ground truth contains pitch, yaw, roll and FoV in the conventions of \cref{sec:supp_geometry}, and the camera position.
% Each pair consists of three parts.
% The first part is the original photo.
% The code release resizes it to $512{\times}512$\,px with preserved aspect ratio and black padding, as in this work.
% The second part is the rendered panorama on the $4096{\times}2048$\,px canvas, with its aspect ratio preserved.
% The third part is the ground truth, which contains pitch, yaw, roll and horizontal FoV in degrees in the conventions of \cref{sec:supp_geometry}, and the camera position.
% The augmented training samples are not part of the release.
% A script of the code release generates them from the pairs.
% The README of the dataset describes the file formats, the coordinate system of the camera positions and how the removed \lar pairs are marked.

%% ===========================================================================
\section{Baselines}
\label{sec:supp_baselines}

\paragraphdot{Generic matchers}
DUSt3R~\cite{wang2024dust3r}, MASt3R~\cite{leroy2024grounding} and MatchAnything~\cite{he2025matchanything} (its ELoFTR variant) match pixels between two images.
They do not estimate an orientation in a panorama by themselves.
We therefore wrap each of them in the same simple search over views of the panorama.
All three use their released weights without fine-tuning, and they do not receive the FoV of the photo.
We evaluate them on the \gp test set.

\emph{Search.}
The original panorama is resampled to $2048{\times}1024$\,px without padding.
From it we render $72$ candidate views with a pinhole camera.
The views have zero roll, the aspect ratio of the photo and $384$\,px on the longer side.
They cover $8$ yaws in steps of $45\dg$, the pitches $0\dg$ and $\pm60\dg$, and the horizontal FoVs $45\dg$, $60\dg$ and $75\dg$.
The matcher matches the photo with every view, and the view with the best score is selected.
There is no further refinement.
The search returns a prediction for all $516$ photos.
Each matcher scores a view from its matches, and the exact score differs by matcher.
For DUSt3R, the confidence of a match is the cosine similarity of its two descriptors.
For MASt3R, it is the mean descriptor confidence of the view.
For MatchAnything, the score uses the homography inliers rather than all matches: we fit the homography with RANSAC at a threshold of $5$\,px and use the number of inliers multiplied by the mean ELoFTR match confidence of those inliers. If there are fewer than four matches, the score is the sum of the match confidences. If the homography fails, it is zero. The roll is obtained from the same homography $H$ as $\operatorname{atan2}(H_{10}-H_{01},H_{00}+H_{11})$, clipped to $\pm45\dg$.     

The predicted yaw and pitch are those of the selected view.
All predicted yaws are therefore multiples of $45\dg$, and all predicted pitches are $0\dg$ or $\pm60\dg$.
Only the roll is estimated from the matches.
This coarse grid limits the accuracy at small thresholds.
Even with a perfect choice of the view, the yaw can be off by up to $22.5\dg$.
The median errors of the matchers are above $46\dg$ (Tab.~\ref{main-tab:sota}), about twice this limit, so the coarse grid alone does not explain them.

\emph{DUSt3R.}
DUSt3R has no head that outputs matches.
An earlier version of our wrapper used only the confidence of its point maps.
It produced no matches on any photo and was not comparable with the other two matchers.
The version in Tab.~\ref{main-tab:sota} uses the patch descriptors of the DUSt3R encoder instead.
It normalizes them to unit length and matches them between the photo and the view as reciprocal nearest neighbors.
Reciprocal means that two patches form a match only if each of them is the nearest neighbor of the other.
% This is a matching baseline built on DUSt3R features and not a trained matching head.
With this version, DUSt3R finds matches on all photos, with a median of $56$ matches on the selected view, and reaches $59.29\dg/46.24\dg$.

\emph{Results.}
MASt3R and MatchAnything find matches on nearly all photos, and three views selected by MatchAnything have no matches.
Their median numbers of matches are $415.5$ and $6{,}865.5$, of which $128$ and $910$ are counted as inliers by the wrapper.

All three matchers are better than the best constant orientation of Tab.~\ref{main-tab:sota}, which places $15.7\%$ of the photos within $20\dg$, compared with $26.2\%$, $24.6\%$ and $30.2\%$ for DUSt3R, MASt3R and MatchAnything.
% All three matchers are better than a constant orientation.
% As this reference we use the best constant orientation: the yaw with the lowest mean error on the test set, the median pitch and zero roll.
% It is chosen with the test labels, so it is an oracle and not a real method.
% It reaches $79.1\dg/75.6\dg$ and places $15.7\%$ of the photos within $20\dg$.
% DUSt3R, MASt3R and MatchAnything place $26.2\%$, $24.6\%$ and $30.2\%$ of the photos within $20\dg$.

The roll errors of MASt3R and MatchAnything are large, $23.3\dg$ and $20.6\dg$ on average (\cref{tab:supp_perangle}).
On these nearly level photos, a constant zero roll has an error of only $0.6\dg$.
The roll estimated from the matches therefore increases their total error.

\emph{Search with the ground-truth FoV.}
We also ran the search with the ground-truth FoV of the photo instead of the three candidate FoVs, which leaves $24$ views.
The errors are then $61.50\dg/46.99\dg$ for DUSt3R, $67.66\dg/53.16\dg$ for MASt3R and $63.63\dg/48.52\dg$ for MatchAnything.
The unknown FoV is therefore not what limits the matchers.
Without the ground-truth FoV, the FoV of the view selected by MASt3R and MatchAnything is off by about $19\dg$ on average.

\paragraphdot{Matching versus view selection}
Sec.~\ref{main-sec:exp_sota} asks why the matchers fail.
Either they cannot match a photo to a rendering, or their search selects the wrong view of the panorama.
To separate the two, we take the first $100$ photos of the \gp test split and match each photo with two views of its panorama.

The \emph{ground-truth view} is rendered at the ground-truth orientation and FoV of the photo.
It shows the same terrain as the photo.
A matcher that can match photos to renderings should therefore work on it.

The \emph{selected view} is the view that the matcher chose by its own search.
It is rendered at the selected yaw and pitch with zero roll, as in the search, and with the ground-truth FoV.
The selected views come from the search with the ground-truth FoV, which has $24$ views.

\emph{Correct matches.}
A match is a pair of pixels, one in the photo and one in the view.
For each of the two pixels we compute its camera ray, which is the direction in which the pixel looks.
For the pixel of the photo we use the ground-truth orientation and FoV of the photo.
For the pixel of the view we use the orientation and FoV of the view.
The panorama is rendered at the camera position.
If the two pixels show the same terrain point, their rays therefore point in the same direction.
We count a match as correct if the angle between the two rays is at most $5\dg$.

This angle is the error of a single match.
It is not the orientation error of Eq.~(\ref{main-eq:error}), which compares two camera rotations.
The threshold of $5\dg$ is coarse, and a match can be correct by this test and still be off by many pixels.
The test shows whether a matcher finds roughly the right terrain, not whether its matches are precise.

\begin{table}[!htb]
\centering
\footnotesize
\setlength{\tabcolsep}{2.6pt}
\begin{tabular}{@{}lccccc@{}}
\toprule
& \multicolumn{2}{c}{Ground-truth view} & \multicolumn{2}{c}{Selected view} & \\
\cmidrule(lr){2-3}\cmidrule(lr){4-5}
Matcher & all & per photo & all & per photo & Lost \\
\midrule
MatchAnything & 65.0 & 58.1 & 23.2 & 17.6 & 35 \\
MASt3R & 87.6 & 61.0 & 0.5 & 1.1 & 64 \\
DUSt3R & 54.9 & 54.2 & 9.4 & 9.2 & 31 \\
\bottomrule
\end{tabular}
\caption{\textbf{Correct matches} (\%) on the first $100$ \gp test photos. A match is correct if the camera rays through its two pixels differ by at most $5\dg$. All: fraction over all matches of all photos together, as in the main paper. Per photo: the fraction is computed for each photo and then averaged over the photos. Lost: number of photos for which more than half of the matches on the ground-truth view are correct, but fewer than $5\%$ on the selected view.}
\label{tab:supp_matching}
\end{table}

\emph{Results.}
\Cref{tab:supp_matching} lists the results.
The fraction over all matches gives more weight to photos with many matches, so the table also lists the fraction per photo.
Both fractions lead to the same conclusion.
On the ground-truth view, more than half of the matches are correct for all three matchers.
On the selected view, at most a quarter are correct.
For MASt3R, the two fractions on the ground-truth view differ a lot ($87.6\%$ and $61.0\%$).
This means that its correct matches are concentrated in photos with many matches.

The last column of the table counts the photos for which the matcher works on the ground-truth view but its search selects a view that shows other terrain.
This is the case for $35$ photos for MatchAnything, $64$ for MASt3R and $31$ for DUSt3R.
The matchers therefore fail mainly in selecting the view and not in matching.
% For DUSt3R we also have the selected views of all $516$ test photos from the run of Tab.~\ref{main-tab:sota}.
% On them, $9.9\%$ of all matches are correct, and $9.4\%$ when averaged over the photos.
% This is close to the values on the $100$ photos.
% For $318$ of the $516$ photos, fewer than $5\%$ of the matches are correct.

\paragraphdot{VCC-2011-m3D}
VCC-2011-m3D~\cite{baboud2011automatic} works in two steps.
It first generates candidate orientations with VCC-2011, a cross-correlation of the edges of the photo with the edges of the rendering.
It then re-ranks these candidates with m3D, a metric that compares the silhouettes in the photo with those of the rendering.
We could not run the original implementation, so we implemented the method ourselves.

\emph{Input.}
The method receives the photo, its ground-truth FoV and the original panorama (without padding) at the camera position.
The photo is resized to a width of $768$\,px, and the panorama to a width of $2048$\,px.
Both images are converted to edge fields, which are computed in the Lab color space.

\emph{Candidates.}
Three generators propose candidate orientations.
The generators \texttt{top} and \texttt{blue} use a skyline of the photo.
The generator \texttt{top} takes the topmost edge in each column, and \texttt{blue} takes the lower border of the blue sky.
A one-dimensional Hough transform matches this skyline to the panorama.
It scans the yaw in $0.5\dg$ steps and the roll over $\pm6\dg$ in $1\dg$ steps, and obtains the pitch from the same Hough vote.
The generator \texttt{vcc} is the cross-correlation of the edge fields of VCC-2011.
It is computed densely with the fast Fourier transform, over yaw and pitch for each roll.
Candidates that do not agree with the skyline are discarded, and nearby candidates are merged.

\emph{Refinement and ranking.}
Each candidate is refined by reprojecting the panorama into the photo, within bounds around the candidate.
The roll of each candidate is then refined by a least-squares fit of the skyline.
The five best candidates are kept.
A logistic re-ranker scores the candidates of all three generators together, and the candidate with the highest score is the result.
This re-ranker is not part of the original method.

For $470$ of the $516$ photos, five candidates remain, and for the others fewer remain after discarding and merging.
The final orientation comes from \texttt{vcc} for $472$ photos, from \texttt{top} for $39$ photos and from \texttt{blue} for $5$ photos.
% The following facts come from the per-query logs of the run of Tab.~\ref{main-tab:sota}.
% The method receives the ground-truth FoV and no initial orientation, and it runs on our panoramas.
% For each photo it scores between one and five candidate orientations, and five for $470$ of the $516$ photos.
% The candidates come from three generators, which the logs call \texttt{vcc}, \texttt{top} and \texttt{blue}.
% The final orientation comes from \texttt{vcc} for $472$ photos, from \texttt{top} for $39$ photos and from \texttt{blue} for $5$ photos.

Its errors per angle and its accuracies are listed in \cref{tab:supp_perangle,tab:supp_recall}.
Its median rotation error ($5.1\dg$) is higher than its median yaw error ($1.8\dg$), because it also contains the pitch and roll errors, whose medians are $2.1\dg$ and $1.3\dg$.
% When the method succeeds, its yaw is precise, with a median yaw error of $1.8\dg$.
% Its median rotation error is higher, $5.1\dg$.
% The rotation error also contains the pitch and roll errors, whose medians are $2.1\dg$ and $1.3\dg$.
% The method fails more often than \method: $32.2\%$ of the photos have an error above $20\dg$, compared with $10.3\%$ for the two-stage \method.

In a paired comparison on the $516$ photos, the two-stage \method has a lower error than VCC-2011-m3D on $352$ photos (paired Wilcoxon $p<10^{-20}$).
Within $1\dg$, the two-stage model places $61$ photos and VCC-2011-m3D $34$ photos.

\paragraphdot{FoV baselines}
\emph{Input.}
All FoV baselines receive the photo without its padding, cropped to its content.
The crop keeps the aspect ratio, and the longer side has $512$\,px, as in our input.

\emph{Fine-tuning.}
For fine-tuning, each baseline starts from its released weights.
The online augmentations of the baselines are switched off, because the samples are already augmented.

\emph{GeoCalib and ParamNet.}
GeoCalib~\cite{veicht2024geocalib} and the two ParamNet models are fine-tuned end-to-end.
ParamNet is the Perspective Fields model~\cite{jin2023perspective} in the code base of GeoCalib.
We initialize it either with the original 360Cities weights or with the OpenPano weights of~\cite{veicht2024geocalib}.
The training code of these models needs images of equal size in a batch.
We therefore fine-tune them on central square crops of the photos and convert the vertical FoV accordingly.
They are evaluated on the full photos.

\emph{AnyCalib.}
AnyCalib~\cite{tiradogarin2025anycalib}, with its pinhole and its generic weights, is fine-tuned on the full photos.

\emph{VGGT.}
For VGGT~\cite{wang2025vggt}, the aggregator is frozen and only the camera head is trained, with an $L_1$ loss on the FoV.
The variant ``photo + pano.\ crops'' gives VGGT eight further views.
These are crops of the panorama at yaw steps of $45\dg$ and zero pitch.
VGGT predicts a FoV for each view.
We know the true FoV of the crops, because we cut them ourselves, so during fine-tuning the $L_1$ loss is applied to their FoV as well. At test time, only the FoV predicted for the photo is used.

\emph{Settings.}
All baselines are fine-tuned on the augmented training samples of \method.
We hold out $10\%$ of the training photos together with all their augmented copies as validation samples, so no photo is in both sets.
This leaves about $92{,}000$ training samples.
GeoCalib, ParamNet and AnyCalib are fine-tuned for $2$ epochs with batches of $8$.
The camera head of VGGT is much cheaper to train and is trained for $30$ epochs with batches of $32$.
The learning rate is $10^{-5}$ for GeoCalib, AnyCalib and VGGT, and $10^{-3}$ for ParamNet.
The backbone of AnyCalib uses a tenth of its learning rate.
Each method keeps the checkpoint with the lowest median FoV error on the validation samples.

%% ===========================================================================
\section{Additional Results}
\label{sec:supp_results}

\paragraphdot{Per-angle errors and accuracies}
\Cref{tab:supp_perangle} splits the orientation error into the errors of the three angles.
\Cref{tab:supp_recall} lists the accuracies at more thresholds than the main paper.

% For all variants of \method, the yaw error is by far the largest of the three.
% The predicted pitch is much better than a constant pitch of zero.
% The roll behaves differently.
% The \gp photos are nearly level, so a constant roll of zero ($0.63\dg/0.35\dg$) is about as accurate as the roll predicted by the two-stage model ($0.65\dg/0.49\dg$).
% On \venturi, the roll of the two-stage model is better than a zero roll ($0.90\dg/0.55\dg$ compared with $1.08\dg/0.69\dg$), and the roll of the one-stage model is worse ($1.27\dg/1.06\dg$).
% A likely reason is that the training rolls span only a narrow range.

\begin{table}[!htb]
\centering
\footnotesize
\setlength{\tabcolsep}{1.6pt}
\resizebox{\linewidth}{!}{%
\begin{tabular}{@{}llcccc@{}}
\toprule
Data & Variant & Pitch & Yaw & Roll & Rotation \\
\midrule
\multirow{11}{*}{\gp} & one-stage & 1.63/1.13 & 15.42/4.00 & 0.67/0.55 & 15.97/4.56 \\
& no padding mask & 1.90/1.34 & 18.06/8.82 & 0.70/0.55 & 18.52/9.18 \\
& two-stage, yaw only & 1.63/1.13 & 11.05/1.48 & 0.67/0.55 & 11.95/2.56 \\
& two-stage & 1.61/1.07 & 11.05/1.48 & 0.65/0.49 & 11.90/2.62 \\
& one-stage + FoV head & 1.67/1.07 & 19.25/8.91 & 0.71/0.59 & 19.62/9.22 \\
& two-stage + FoV head & 1.78/1.19 & 14.92/3.44 & 0.87/0.64 & 15.67/4.37 \\
& VCC-2011-m3D (our reimpl.) & 4.10/2.06 & 32.65/1.82 & 1.62/1.30 & 34.24/5.10 \\
& DUSt3R & 6.87/5.54 & 51.81/29.97 & -- & 59.29/46.24 \\
& MASt3R & 9.33/5.89 & 49.45/22.94 & 23.34/20.40 & 61.14/46.84 \\
& MatchAnything & 11.47/6.06 & 57.55/35.60 & 20.57/15.39 & 64.91/49.82 \\
& constant $0\dg$ & 6.76/5.54 & -- & 0.63/0.35 & -- \\
\midrule
\multirow{7}{*}{\venturi} & one-stage & 0.76/0.61 & 12.16/3.66 & 1.27/1.06 & 12.68/4.23 \\
& no padding mask & 0.93/0.75 & 16.28/8.34 & 0.99/0.62 & 16.65/8.48 \\
& two-stage, yaw only & 0.76/0.61 & 6.97/1.35 & 1.27/1.06 & 7.74/2.18 \\
& two-stage & 0.55/0.44 & 6.97/1.35 & 0.90/0.55 & 7.43/1.78 \\
& one-stage + FoV head & 0.82/0.65 & 13.93/4.95 & 1.32/0.98 & 14.37/5.43 \\
& two-stage + FoV head & 0.55/0.44 & 9.12/2.79 & 1.05/0.69 & 9.54/3.08 \\
& constant $0\dg$ & 3.88/3.57 & -- & 1.08/0.69 & -- \\
\bottomrule
\end{tabular}}
\caption{\textbf{Per-angle errors} (mean/median, degrees). Rotation: geodesic error (Eq.~(\ref{main-eq:error})). Constant $0\dg$: the error of always predicting a pitch or a roll of zero.}
\label{tab:supp_perangle}
\end{table}

\begin{table}[!htb]
\centering
\footnotesize
\setlength{\tabcolsep}{2.6pt}
\resizebox{\linewidth}{!}{%
\begin{tabular}{@{}llcccccc@{}}
\toprule
& & ${<}1\dg$ & ${<}2\dg$ & ${<}5\dg$ & ${<}10\dg$ & ${<}20\dg$ & ${<}45\dg$ \\
\midrule
\multirow{6}{*}{\gp} & one-stage & 5.2 & 19.0 & 51.9 & 72.1 & 81.0 & 90.1 \\
& \quad + FoV head & 1.7 & 8.9 & 30.6 & 52.5 & 75.8 & 88.4 \\
& two-stage & 11.8 & 38.6 & \textbf{74.8} & \textbf{85.5} & \textbf{89.7} & \textbf{92.2} \\
& \quad + FoV head & 5.6 & 19.8 & 55.8 & 73.1 & 85.9 & 89.9 \\
& VCC-2011-m3D (our reimpl.) & 6.6 & 22.5 & 49.2 & 64.0 & 67.8 & 73.3 \\
& CF-VCC-2011 (GT FoV) & {\boldmath${\approx}39$} & \textbf{45.6} & 51.6 & 54.1 & 59.5 & 70.0 \\
\midrule
\multirow{4}{*}{\venturi} & one-stage & 2.9 & 18.6 & 56.2 & 78.9 & 85.8 & 91.1 \\
& \quad + FoV head & 6.0 & 21.4 & 47.2 & 66.5 & 82.2 & 90.5 \\
& two-stage & \textbf{18.4} & \textbf{56.7} & \textbf{83.6} & \textbf{91.0} & \textbf{93.7} & \textbf{95.3} \\
& \quad + FoV head & 7.3 & 29.5 & 68.3 & 83.0 & 89.2 & 93.6 \\
\bottomrule
\end{tabular}}
\caption{\textbf{Accuracy} (\% of images with an orientation error below the threshold). VCC-2011-m3D also receives the ground-truth (GT) FoV. The CF-VCC-2011 values are read from the curve digitized from~\cite{brejcha2018camera} and are approximate below $2\dg$.}
\label{tab:supp_recall}
\end{table}

\paragraphdot{Dependence on the FoV}
We checked whether the orientation error of the two-stage model depends on the FoV.
Across all \gp test photos, the error is not correlated with the FoV (Spearman $r_s=0.02$, $p=0.74$).
However, it is the lowest for the most frequent FoVs.
The errors are $16.6\dg/3.1\dg$ for FoVs below $20\dg$ ($50$ photos), $13.0\dg/2.7\dg$ for $20\dg$--$40\dg$ ($87$ photos), $9.6\dg/2.4\dg$ for $40\dg$--$60\dg$ ($220$ photos), $12.7\dg/2.8\dg$ for $60\dg$--$80\dg$ ($137$ photos) and $15.0\dg/5.0\dg$ above $80\dg$ ($22$ photos).

% \emph{Error relative to the FoV.}
% The same error in degrees matters more for a narrow photo than for a wide one.
% An error of $3\dg$ shifts the outline of a photo with a FoV of $15\dg$ by a fifth of its width.
% For a photo with a FoV of $60\dg$, the same error shifts the outline by only a twentieth of its width.
% We therefore also divide the orientation error of each photo by its horizontal FoV.

% Over all \gp test photos, the median of this relative error is $5.3\%$, and $71.5\%$ of the photos are below $10\%$.
% In the five FoV ranges above, the medians are $23.2\%$, $8.0\%$, $4.7\%$, $4.1\%$ and $5.3\%$.
% Narrow photos have the largest error relative to their size, although their error in degrees is similar to that of the other photos.
% On \venturi, all frames have the same FoV.
% There, the median relative error is $3.1\%$, and $85.7\%$ of the frames are below $10\%$.

\paragraphdot{FoV accuracy}
\Cref{tab:supp_fovacc} lists the FoV errors and accuracies of the FoV head and of the three second-stage branches (\cref{sec:supp_fov}).
On \gp, the mean errors of the branches differ from that of the FoV head by at most $0.05\dg$, and no branch improves its median error.
On \venturi, the branches lower the error.

% All \venturi frames have the same FoV of $57.9\dg$.
% This lets us look at the predicted FoVs themselves, not only at their errors.
% The first-stage FoV head predicts a mean FoV of $61.9\dg$ with a standard deviation of $4.4\dg$.
% The second-stage offset head predicts a mean FoV of $61.4\dg$ with a standard deviation of $3.8\dg$.
% Both overestimate the FoV, by $4.0\dg$ and $3.5\dg$ on average.
% The offset head makes the predictions slightly more consistent and slightly less biased, but most of the overestimation remains.

\begin{table}[!htb]
\centering
\footnotesize
\setlength{\tabcolsep}{2.6pt}
\resizebox{\linewidth}{!}{%
\begin{tabular}{@{}lcccccccc@{}}
\toprule
& \multicolumn{4}{c}{\gp} & \multicolumn{4}{c}{\venturi} \\
\cmidrule(lr){2-5}\cmidrule(lr){6-9}
& Mean/Med. & ${\le}2\dg$ & ${\le}5\dg$ & ${\le}10\dg$ & Mean/Med. & ${\le}2\dg$ & ${\le}5\dg$ & ${\le}10\dg$ \\
\midrule
FoV head (one-stage) & 7.65/5.40 & \textbf{23.1} & \textbf{47.5} & 72.7 & 5.52/5.77 & 10.3 & 33.7 & \textbf{97.7} \\
+ offset head & 7.62/5.70 & 17.4 & 45.5 & 73.6 & 4.26/3.87 & \textbf{24.5} & \textbf{62.6} & 96.4 \\
+ offset head, own pooling & 7.60/5.96 & 20.9 & 44.6 & 70.9 & 4.78/4.69 & 17.9 & 54.5 & 96.3 \\
+ ray-field head & 7.61/5.82 & 21.7 & 45.0 & \textbf{73.8} & 4.59/4.49 & 17.1 & 57.6 & 97.1 \\
\bottomrule
\end{tabular}}
\caption{\textbf{FoV errors} (mean/median, degrees) and accuracies (\% of images with a FoV error of at most the threshold).}
\label{tab:supp_fovacc}
\end{table}

% \paragraphdot{\venturi failure analysis}
% \emph{Large rolls.}
% On the $93$ \venturi frames with $|\gamma|>5\dg$ (Sec.~\ref{main-sec:exp_sota}), the roll error of the two-stage model is $6.3\dg/6.3\dg$.
% Their orientation error is $26.6\dg/7.8\dg$, compared with $7.4\dg/1.8\dg$ on all frames.

\paragraphdot{Seam of the \venturi panoramas}
The \venturi panoramas are padded on the left and right, so their content has a seam at a yaw of $\pm180\dg$.
Views near this seam are not systematically harder.
The $202$ frames whose true yaw lies within $20\dg$ of the seam have an error of $6.1\dg/2.4\dg$.
The other frames have an error of $7.5\dg/1.8\dg$.

\paragraphdot{All second-stage variants}
\Cref{tab:supp_refine} lists all second stages that we evaluated.
The second column says which angles the second stage refines.
``All'' refines yaw, pitch and roll.
``Yaw'' refines only the yaw and keeps the pitch and the roll of the first stage.

\emph{Gating.}
Gating means that the yaw is refined only if the confidence of the second stage is high enough, $\rho_2\ge\tau$.
Otherwise the first-stage yaw is kept.
Gating is not better than always refining the yaw at any threshold.
The means are higher, and the medians are equal or higher.
The reason is that $\rho_2$ lies in a narrow range and does not detect windows that miss the photo (see Selective prediction below).

\begin{table}[!htb]
\centering
\footnotesize
\setlength{\tabcolsep}{2.3pt}
\begin{tabular}{@{}llcccc@{}}
\toprule
& & \multicolumn{2}{c}{\gp} & \multicolumn{2}{c}{\venturi} \\
\cmidrule(lr){3-4}\cmidrule(lr){5-6}
Variant & Refines & Mean & Med. & Mean & Med. \\
\midrule
stage 1, epoch 25 & -- & 17.01 & 7.79 & 23.64 & 9.88 \\
stage 1, epoch 50 & -- & 16.99 & 5.91 & 18.29 & 5.03 \\
stage 1, epoch 80 (one-stage) & -- & 15.97 & 4.56 & 12.68 & 4.23 \\
\midrule
from scratch, S1 e80 (\method) & yaw & 11.95 & \textbf{2.56} & 7.74 & 2.18 \\
 & all & 11.90 & 2.62 & \textbf{7.43} & \textbf{1.78} \\
\quad gated, $\tau=0.5$ & yaw & 12.08 & 2.58 & 9.02 & 2.18 \\
\quad gated, $\tau=0.6$ & yaw & 12.85 & 2.67 & 9.85 & 2.21 \\
\quad gated, $\tau=0.7$ & yaw & 14.78 & 4.11 & 12.05 & 4.09 \\
\quad gated, $\tau=0.8$ & yaw & 15.65 & 4.44 & 12.59 & 4.21 \\
from scratch, S1 e25 & yaw & 11.84 & 2.78 & 11.31 & 2.07 \\
 & all & \textbf{11.72} & 2.61 & 11.20 & 1.94 \\
fine-tuned, S1 e25, 4K & yaw & 12.43 & 3.71 & 15.99 & 2.67 \\
 & all & 12.76 & 4.15 & 16.22 & 2.97 \\
fine-tuned, S1 e25, 8K & yaw & 12.48 & 3.59 & 15.11 & 2.69 \\
 & all & 12.62 & 3.97 & 15.26 & 2.85 \\
fine-tuned, S1 e50 & yaw & 14.29 & 3.35 & 15.15 & 2.63 \\
 & all & 14.41 & 3.62 & 15.06 & 2.51 \\
fine-tuned, S1 e50, empirical offsets & yaw & 14.64 & 3.27 & 14.33 & 2.68 \\
 & all & 14.77 & 3.49 & 14.17 & 2.39 \\
\midrule
FoV model: offset head & all & 15.67 & 4.37 & 9.54 & 3.08 \\
FoV model: offset head, own pooling & all & 15.57 & 4.43 & 9.55 & 3.03 \\
FoV model: ray-field head & all & 15.48 & 4.18 & 10.17 & 3.09 \\
\bottomrule
\end{tabular}
\caption{\textbf{All second-stage variants} (degrees), each trained for $50$ epochs. S1 eX: the first stage of epoch X, whose yaw centers the window. Fine-tuned: the second stage is initialized from this first stage. From scratch: all layers except the pretrained encoder are randomly initialized, and both ``from scratch'' rows use the same trained second stage. 4K, 8K: the test windows are cut from the 4K canvas (default) or from the 8K rendering (\cref{sec:supp_geometry}). FoV model: second stages fine-tuned from the one-stage model with FoV head (epoch $80$).}
\label{tab:supp_refine}
\end{table}

\paragraphdot{Window source and JPEG quality}
\Cref{tab:supp_window} adds to the question ``zoom or detail?'' of Sec.~\ref{main-sec:exp_refine}.
At test time, the window can be cut from the 4K canvas and upsampled, which adds no new detail, or from the 8K rendering, which contains real detail.
The two ways differ by less than $1\dg$ in mean and median error, so the additional detail makes almost no difference.
Apart from their sharpness, the two windows are nearly identical (PSNR of $43$ to $47$\,dB, SSIM of at least $0.99$), and the terrain lies at the same pixels in both.
The JPEG quality of the test windows changes the mean and median errors by at most $0.02\dg$.
% \Cref{tab:supp_window} adds to the question ``zoom or detail?'' of Sec.~\ref{main-sec:exp_refine}.
% The second stage sees the terrain at twice the angular resolution of the first stage.
% At test time, its window can be produced in two ways.
% It can be cut from the $4$K canvas and upsampled, which adds no new detail.
% Or it can be cut from the $8$K rendering, which contains real detail at the higher resolution.

% The two ways differ by less than $1\dg$ in mean and median error, and neither is consistently better.
% Both use the same second-stage model, which was trained on $8$K windows.
% The additional detail of the $8$K rendering therefore makes almost no difference at test time.

% The two windows are nearly identical apart from their sharpness.
% The terrain lies at the same pixels in both windows, and we measured no shift, scale or rotation between them.
% Their mean absolute difference is $0.21$ to $0.55$ gray levels (PSNR of $43$ to $47$\,dB, SSIM of at least $0.99$).
% The $8$K window is sharper and has about twice as much fine detail (measured by the energy of the Laplacian).

\begin{table}[!htb]
\centering
\footnotesize
\begin{tabular}{@{}lcccc@{}}
\toprule
& \multicolumn{2}{c}{\gp} & \multicolumn{2}{c}{\venturi} \\
\cmidrule(lr){2-3}\cmidrule(lr){4-5}
Window & Mean & Med. & Mean & Med. \\
\midrule
4K, JPEG 100 & 12.43 & 3.71 & 15.99 & 2.67 \\
4K, JPEG 95 & 12.41 & 3.69 & 15.99 & 2.67 \\
8K, JPEG 100 & 12.48 & 3.59 & 15.11 & 2.69 \\
8K, JPEG 95 & 12.47 & 3.61 & 15.11 & 2.68 \\
\bottomrule
\end{tabular}
\caption{\textbf{Source resolution and JPEG quality of the refinement window} (degrees). The second stage is the one fine-tuned from the first stage of epoch 25, and it refines the yaw. 4K: $4096{\times}2048$\,px canvas. 8K: $8192{\times}4096$\,px rendering.}
\label{tab:supp_window}
\end{table}

\paragraphdot{Several first-stage hypotheses}
The second stage fails when the first-stage yaw is more than $90\dg$ off, because its window then misses the photo (Sec.~\ref{main-sec:exp_refine}).
The first stage predicts a whole distribution over the yaw, and this distribution often has more than one peak.
We tested on \gp whether refining several peaks can recover these failures.

\emph{Hypotheses.}
We smooth the first-stage yaw distribution with a Gaussian ($\sigma=3$ bins) and take its three strongest local maxima that are at least $30\dg$ apart.
A bin is a local maximum if it is the highest within $\pm15$ bins.
We describe each maximum by two numbers, which we compute from the unsmoothed distribution within $\pm15$ bins around it.
The first number is the circular mean, which is the yaw of the hypothesis.
The second number is the probability mass.

The first hypothesis is always the circular mean of the whole distribution, as in the main paper.
In addition, every maximum that lies at least $45\dg$ from this mean and has a mass of at least $0.02$ becomes a further hypothesis.
The second stage refines every hypothesis on its own $180\dg$ window.
We did not tune these thresholds.

$417$ of the $516$ photos have at least one further hypothesis.
Of these photos, $274$ have one, $135$ have two and $8$ have three, which gives $568$ additional refinements.
Among them are all $21$ photos whose first-stage yaw is more than $90\dg$ off.

\emph{Upper bound.}
Suppose we choose the best hypothesis of each photo with the ground truth.
This choice is an oracle, because it uses the ground truth and is not available in practice.
It lowers the error from $11.90\dg/2.62\dg$ to $5.14\dg/2.49\dg$ and raises the fraction of photos within $20\dg$ from $89.7\%$ to $95.0\%$.
It changes the result of $44$ photos.
$21$ photos have a first-stage yaw that is more than $90\dg$ off, and the oracle brings $18$ of them below an error of $20\dg$.
So the correct yaw is often among the hypotheses.

\emph{Choosing without the ground truth.}
For the $18$ photos that the oracle recovers, the correct hypothesis has a median mass of only $0.12$, while the hypothesis at the circular mean has $0.47$.
The mass therefore does not identify the correct hypothesis.
The confidence of the second stage does not identify it either.
Choosing the hypothesis with the highest $\rho_2$ changes $240$ photos, $26$ for the better and $214$ for the worse, and raises the error to $53.94\dg/6.50\dg$.
Choosing the highest product of mass and $\rho_2$ changes $30$ photos, $15$ for the better and $15$ for the worse, and gives $12.66\dg/2.60\dg$.

We found no reliable way to choose among the hypotheses.
For this reason, the main paper names a geometric verification as a possible way to choose (Sec.~\ref{main-sec:conclusion}).

\paragraphdot{Selective prediction}
A confidence can be used to reject uncertain predictions.
\Cref{tab:supp_selective} lists the coverage and the error of the kept images for several thresholds $\tau$.
The coverage is the share of images whose confidence is at least $\tau$.

The confidence of the second stage, $\rho_2$, lies in a narrow range.
Only $19.8\%$ of the \gp photos and $7.2\%$ of the \venturi frames have $\rho_2\ge0.7$.
Thresholds on $\rho_2$ are therefore coarse, because a small change of $\tau$ changes the coverage a lot.
In addition, $\rho_2$ does not detect windows that miss the photo.
Ranking the images by the product $\rho_1\rho_2$ (Fig.~\ref{main-fig:results}) avoids both problems.

% We also summarize each ranking by the area under its risk-coverage curve~\cite{geifman2017selective}.
% This is the mean error of the kept images, averaged over all coverages, and lower is better.
% On \gp it is $4.97\dg$ for $\rho_1\rho_2$, $10.19\dg$ for $\rho_2$ alone and $7.23\dg$ for the one-stage model with $\rho_1$.
% On \venturi the values are $2.53\dg$, $7.40\dg$ and $4.57\dg$.

\begin{table}[!htb]
\centering
\footnotesize
\setlength{\tabcolsep}{2.8pt}
\resizebox{\linewidth}{!}{%
\begin{tabular}{@{}llcccccc@{}}
\toprule
& $\tau$ & none & 0.5 & 0.6 & 0.7 & 0.8 & 0.9 \\
\midrule
\multirow{2}{*}{\gp, one-stage, $\rho_1$} & coverage & 100 & 83.9 & 79.7 & 70.2 & 55.0 & 25.6 \\
& mean/med. & 16.0/4.6 & 10.2/4.1 & 9.7/3.8 & 8.3/3.4 & 5.9/3.2 & 5.7/3.2 \\
\multirow{2}{*}{\gp, two-stage, $\rho_2$} & coverage & 100 & 96.3 & 89.1 & 19.8 & 1.0 & 0.0 \\
& mean/med. & 11.9/2.6 & 10.0/2.5 & 9.0/2.4 & 10.2/2.3 & 56.0/6.2 & -- \\
\multirow{2}{*}{\gp, two-stage, $\rho_1\rho_2$} & coverage & 100 & 60.9 & 31.8 & 0.0 & 0.0 & 0.0 \\
& mean/med. & 11.9/2.6 & 4.1/2.1 & 4.3/2.2 & -- & -- & -- \\
\midrule
\multirow{2}{*}{\venturi, one-stage, $\rho_1$} & coverage & 100 & 82.5 & 77.9 & 72.1 & 63.7 & 43.9 \\
& mean/med. & 12.7/4.2 & 6.7/3.3 & 5.7/3.1 & 4.3/3.0 & 3.8/2.9 & 3.0/2.4 \\
\multirow{2}{*}{\venturi, two-stage, $\rho_2$} & coverage & 100 & 94.9 & 89.2 & 7.2 & 0.2 & 0.0 \\
& mean/med. & 7.4/1.8 & 5.8/1.7 & 5.0/1.7 & 15.5/2.3 & 4.1/2.4 & -- \\
\multirow{2}{*}{\venturi, two-stage, $\rho_1\rho_2$} & coverage & 100 & 68.1 & 41.0 & 0.0 & 0.0 & 0.0 \\
& mean/med. & 7.4/1.8 & 2.2/1.6 & 1.9/1.6 & -- & -- & -- \\
\bottomrule
\end{tabular}}
\caption{\textbf{Selective prediction.} Coverage (\%) and mean/median orientation error (degrees) of the images with a confidence of at least $\tau$. A dash means that no image is kept.}
\label{tab:supp_selective}
\end{table}

\begin{figure*}[t]
\centering
\includegraphics[width=0.96\textwidth]{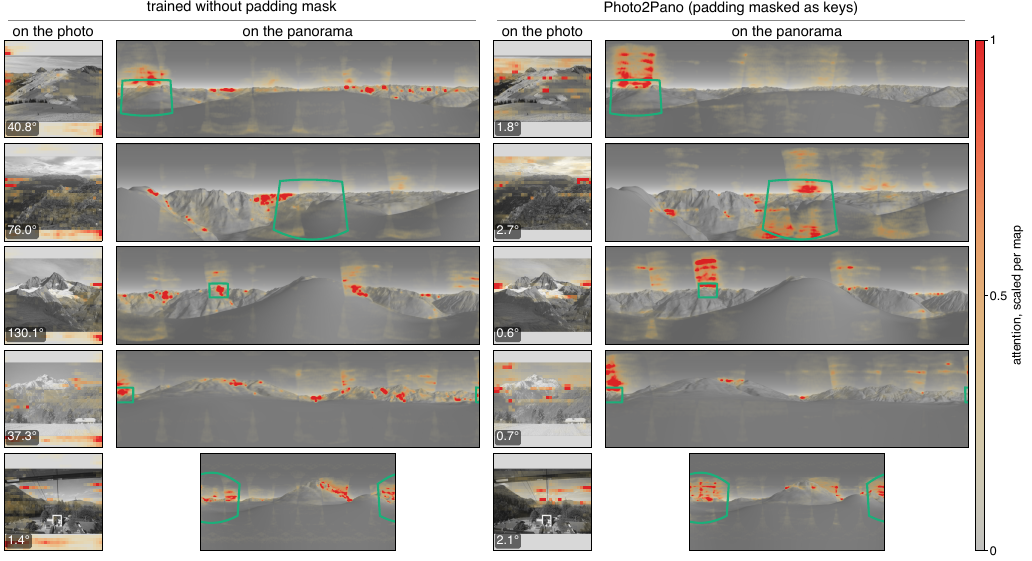}
\caption{\textbf{Cross-attention maps} on five further \gp test photos, shown as in Fig.~\ref{main-fig:attention}. We chose the examples among photos on which the model without mask fails, and added typical cases. In one row the panorama is narrower. This is an unpadded canvas, whose content covers a larger range of elevations. Numbers: orientation error of each model. The model without mask attends to the padding bands in all examples. In these examples, the attention of \method on the panorama is concentrated on the region of the photo. On the $40$ photos of the attention statistics, the two models do not differ significantly in this respect (\cref{sec:supp_results}).}
\label{fig:supp_attention}
\end{figure*}

\paragraphdot{Attention statistics}
\Cref{fig:supp_attention} shows attention maps on five further \gp test photos. We measured how much attention and pooling weight the padding receives on $40$ random \gp test photos.
On these photos, the padding covers $30.4\%$ of the photo tokens.

% \emph{Panorama-to-photo attention.}
% In the model trained without mask, the padding receives $37.9\%$ of the panorama-to-photo attention, averaged over the panorama tokens and the heads.
% This is more than its share of the tokens, and it holds on $92\%$ of the photos.
% If we evaluate \method without the mask, the padding receives $23.1\%$, which is less than its share on $82\%$ of the photos.

\emph{Photo-to-panorama attention.}
In this direction, we ask how much of the attention of the content tokens of the photo falls on the correct part of the panorama.
The panorama patches inside the ground-truth outline of the photo make up $4.0\%$ of all panorama patches.
They receive $20.0\%$ of this attention in \method and $17.3\%$ in the model without mask, and the difference is not significant (paired Wilcoxon $p=0.26$).
The mask therefore changes mainly the panorama-to-photo direction (Sec.~\ref{main-sec:crossattn}).

\emph{Pooling.}
In the attention pooling of the photo, the padding receives $12.3\%$ of the weight in the model without mask and $47.1\%$ in \method.
The mask is used only in the cross-attention, so the pooling still runs over all photo tokens, including the padding.

\begin{figure*}[t]
\centering
\includegraphics[width=\textwidth]{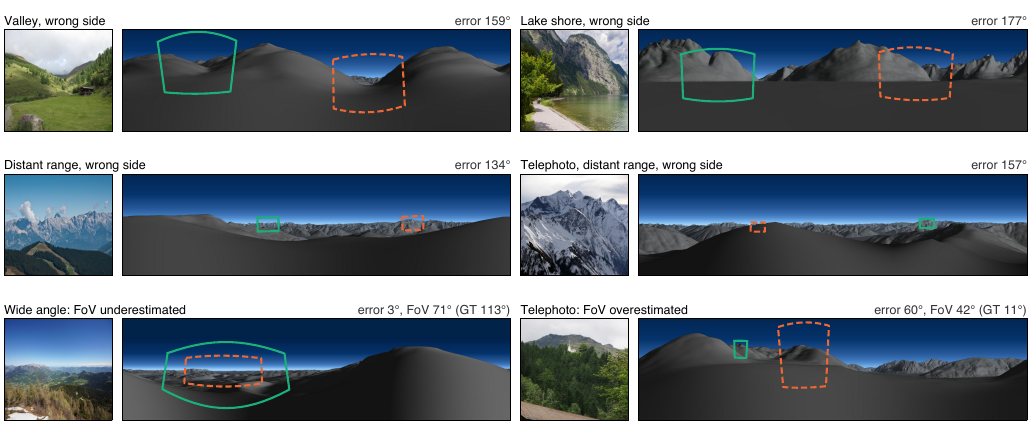}
\caption{\textbf{Failure cases} (selected) on \gp. Green: ground-truth outline of the photo in the $360\dg$ band of the panorama. Dashed orange: predicted outline. Top two rows: the two-stage \method. Its outline is drawn with the ground-truth FoV, as in Fig.~\ref{main-fig:teaser}. Bottom row: the two-stage model with FoV head, drawn with its predicted FoV. The FoV errors occur at the extremes of the FoV range.}
\label{fig:supp_failures}
\end{figure*}

\paragraphdot{Role of the padding tokens}
The padding tokens of the photo contain no image content, yet they receive almost half of the pooling weight.

\emph{Pooling over a subset.}
We restrict the photo pooling to a subset of the tokens, on all $516$ \gp test photos.
For \method, pooling only over the padding tokens raises the error from $15.97\dg/4.56\dg$ to $17.22\dg/5.06\dg$ (paired Wilcoxon $p=2\cdot10^{-5}$).
Pooling only over the content tokens raises it to $16.46\dg/4.85\dg$ ($p=0.008$).
So each subset alone is only slightly worse than all tokens.
For the model without mask, pooling only over the padding tokens raises the error from $18.52\dg/9.18\dg$ to $22.07\dg/10.33\dg$ ($p<10^{-11}$), and pooling only over the content tokens gives $18.80\dg/9.53\dg$ ($p=0.04$).
In this model, the padding tokens alone are therefore clearly worse.

\emph{Where the padding tokens look.}
In Eq.~(\ref{main-eq:ca2}), every photo token attends to the panorama.
In \method, the padding tokens put more of their attention on the panorama patches inside the ground-truth outline than the content tokens do, $24.4\%$ compared with $20.0\%$ on average.
This holds on $32$ of the $40$ photos of the attention statistics (paired Wilcoxon $p<10^{-6}$).
The attention of the padding tokens is also spread over fewer panorama tokens than that of the content tokens.
We measure this by the effective number of panorama tokens that a photo token attends to, which is the exponential of the entropy of its attention.
If a token spread its attention evenly over $n$ panorama tokens, this number would be exactly $n$.
Of the $32{,}768$ panorama tokens, it is $6{,}709$ for the padding tokens and $11{,}474$ for the content tokens.
In the model without mask, it is the other way round.
There, the padding tokens put less attention inside the outline than the content tokens, $14.3\%$ compared with $17.3\%$, and more on only $13$ of the $40$ photos.

\emph{Where the information comes from.}
A further test shows that the padding tokens obtain their information from the panorama.
We pool over the padding tokens as they leave the encoder, without their update in Eq.~(\ref{main-eq:ca2}).
On the $40$ photos of the attention statistics, the error of \method then rises from $11.57\dg/4.25\dg$ with pooling over all tokens to $76.23\dg/72.96\dg$.

In summary, the padding tokens of \method carry information about the location of the photo, and they obtain it from the panorama in Eq.~(\ref{main-eq:ca2}).
The content tokens carry nearly the same information.
This is consistent with the small effect of removing the padding from the pooling.

\paragraphdot{Further sink-token variants}
Besides the variants ``+ 1 sink token'' and ``+ 8 sink tokens'' of Tab.~\ref{main-tab:ablation}a, we also trained the same model with $2$ and with $4$ sink tokens.
Both are worse than \method.
On \gp they reach $20.39\dg/10.50\dg$ and $20.53\dg/9.24\dg$, and on \venturi $14.81\dg/4.73\dg$ and $24.71\dg/8.05\dg$.

%% ===========================================================================
\section{Preliminary Experiments}
\label{sec:supp_prelim}

Before the final models, we tried several alternatives in short runs (\cref{tab:supp_short}).
They replace the encoder, or they use separate attention pooling or separate cross-attention for the two modalities instead of shared ones.
All runs are trained without the padding mask and evaluated after $5$ epochs.
Their errors are therefore much higher than in the main paper, and only the rows of the table can be compared with each other.
The first row, ``PE-Spatial-T, fine-tuned'', has the architecture of our final model, and the other rows change one part of it.
It is the checkpoint of epoch $5$ of the model ``no padding mask'' in Tab.~\ref{main-tab:ablation}a.
The run with separate cross-attention predicts almost the same yaw and pitch for every photo, and a roll far from zero (about $150\dg$ on \gp).
It ignores the input and failed to train, so it is even worse than random rotations ($127\dg$).

\begin{table}[!htb]
\centering
\footnotesize
\setlength{\tabcolsep}{3.0pt}
\begin{tabular}{@{}lcccc@{}}
\toprule
& \multicolumn{2}{c}{\gp} & \multicolumn{2}{c}{\venturi} \\
\cmidrule(lr){2-3}\cmidrule(lr){4-5}
Variant (no padding mask) & Mean & Med. & Mean & Med. \\
\midrule
PE-Spatial-T, fine-tuned & 25.44 & 17.45 & 29.77 & 16.28 \\
PE-Spatial-T, frozen & 38.89 & 25.81 & 44.98 & 23.08 \\
ResNet-18~\cite{he2016deep} & 47.34 & 34.01 & 64.76 & 42.55 \\
DINOv2-S~\cite{oquab2024dinov2} ($518$\,px photo) & 78.65 & 74.93 & 85.89 & 88.42 \\
RegNetY-400MF~\cite{radosavovic2020designing} & 99.76 & 102.19 & 81.80 & 80.15 \\
separate attention pooling & 57.34 & 45.71 & 70.81 & 56.69 \\
separate cross-attention & 162.05 & 164.07 & 150.01 & 159.14 \\
\bottomrule
\end{tabular}
\caption{\textbf{Short runs} of the model without mask after $5$ epochs. Mean and median orientation errors in degrees.}
\label{tab:supp_short}
\end{table}

%% ===========================================================================
\section{Qualitative Results}
\label{sec:supp_qual}

\paragraphdot{Failures of the two-stage model on \gp}
The largest errors are mostly caused by a first-stage yaw on the wrong side of the panorama (\cref{fig:supp_failures}).
This happens where the terrain is self-similar, for example when a valley is seen in the opposite direction or along a long, uniform distant range.

$53$ photos have an error above $20\dg$ after the second stage.
We divide them by how far off the first-stage yaw is.
For $21$ photos, the first-stage yaw is more than $90\dg$ off, so the window misses the photo.
$18$ of them end with an error above $90\dg$ after the second stage, and the other $3$ between $20\dg$ and $90\dg$.
For $25$ photos, the first-stage yaw is between $20\dg$ and $90\dg$ off.
$12$ of these $25$ photos lie beyond the largest offset seen in training.
For the remaining $7$ photos, the first stage is already close, with errors of $1.8\dg$ to $9.8\dg$, but the second stage raises them to $24\dg$--$55\dg$.

{
    \small
    \bibliographystyle{ieeenat_fullname}
    \bibliography{main}
}